\documentclass[preprint,12pt,number]{elsarticle}
\usepackage[utf8]{inputenc}
\usepackage{textgreek}

\biboptions{sort&compress}
\usepackage[a4paper,
            bindingoffset=0.2in,
            left=0.5in,
            right=0.5in,
            top=0.7in,
            bottom=0.7in,
            footskip=.25in]{geometry}

\usepackage{array}
\usepackage{booktabs}
\usepackage{multirow}
\usepackage{siunitx}
\usepackage{verbatim}
\usepackage{enumitem}
\usepackage[hidelinks]{hyperref}
\usepackage{adjustbox}
\usepackage{color,soul}
\usepackage{caption}
\usepackage{subcaption}
\usepackage{array}
\usepackage[dvipsnames]{xcolor}
\usepackage[table]{xcolor}

\usepackage[utf8]{inputenc}
\usepackage{mathtools, nccmath}

\usepackage{amsmath, amsfonts}
\usepackage{amssymb}
\usepackage[mathlines]{lineno}
\usepackage{lineno}

\usepackage{hhline}
\usepackage{textcomp}
\usepackage{graphicx}
\usepackage{algorithm} 
\usepackage{algpseudocode}
\usepackage{algorithmicx}
\usepackage[figurename=Fig.]{caption}

\usepackage{wrapfig}
\DeclareCaptionLabelFormat{custom}{\textbf{#1 #2}}
\DeclareCaptionLabelSeparator{custom}{. }
\DeclareCaptionFormat{custom}{#1#2 #3}
\makeatletter
\def\ps@pprintTitle{%
  \let\@oddhead\@empty%
  \let\@evenhead\@empty%
  \def\@oddfoot{}%
  \let\@evenfoot\@oddfoot}

\begin{document}

\begin{frontmatter}

\title{Spatiotemporal Learning of Microstructure Evolution in Coupled Phase-Field Systems from Partial Physical State Observations}

\author[inst1]{{Naga Sri Madhavareddy}\fnref{equal}}

\author[inst2]{{Michael Trimboli}\fnref{equal}}

\author[inst3]{Ke-Gang Wang\corref{cor1}}
\author[inst2]{Xianqi Li\corref{cor1}}

\fntext[equal]{Equal contribution}
\cortext[cor1]{Corresponding authors}

\affiliation[inst1]{organization={Department of Aerospace, Physics \& Space Sciences},
            addressline={Florida Institute of Technology}, 
            city={Melbourne},
            state={FL},
            postcode={32901}, 
            country={USA}} 

\affiliation[inst2]{organization={Department of Mathematics and Systems Engineering},
            addressline={Florida Institute of Technology}, 
            city={Melbourne},
            state={FL},
            postcode={32901}, 
            country={USA}}

\affiliation[inst3]{organization={Department of Mechanical and Civil Engineering},
            addressline={Florida Institute of Technology}, 
            city={Melbourne},
            state={FL},
            postcode={32901}, 
            country={USA}}

\begin{abstract}
Accurate prediction of microstructure evolution is important for understanding and accelerating materials processes, yet forecasting coupled phase-field dynamics from incomplete physical-state observations remains challenging. In this work, we investigate a fully convolutional, non-recurrent spatiotemporal learning framework for predicting microstructure evolution in two distinct coupled phase-field systems: diffusion-driven phase coarsening and dendritic growth. Using only single-channel microstructure sequences rather than the complete set of coupled physical fields, the framework learns to predict future morphological evolution through direct multi-frame forecasting and iterative long-horizon prediction. For phase coarsening, the model reproduces particle growth and disappearance, with predicted particle-size distributions and coarsening statistics showing good agreement with reference simulations. Long-horizon experiments demonstrate that meaningful statistical evolution trends can be captured even as spatial prediction errors accumulate. Comparisons of different forecasting configurations further reveal differences between pixel-wise accuracy and the computational efficiency of direct multi-frame prediction. For dendritic growth, the framework captures anisotropic crystal growth and secondary branching structures, as demonstrated by geometric descriptors and skeleton-based morphological analysis. The fully convolutional architecture also enables efficient inference without recurrent hidden-state propagation. These findings demonstrate the potential of spatiotemporal learning for predicting complex microstructure evolution from partial physical-state observations, while highlighting the importance of evaluating both spatial accuracy and physically meaningful morphological statistics.
\end{abstract}


\end{frontmatter}

% adding line numbers
%\linenumbers

\section{Introduction}

Microstructure evolution accompanies changes in internal material structures and phase transformations during processing, and plays an important role in material behavior. The characteristics of microstructures, such as grain size, precipitate (particle) size, particle size distribution (PSD) and interfacial morphology, directly influence the mechanical, thermal, electrical and chemical properties \cite{KGWang05}. As such, understanding and predicting  microstructure evolution is essential to the design and optimization of materials including metals and alloys, ceramics, polymers, and biomaterials \cite{wangb1}.
The overall performance of these materials is strongly influenced by the spatial arrangement and characteristics of individual grains or precipitates, and interfaces between different phases \cite{KGWang05}.

Microstructure evolution in materials can proceed through different mechanisms, including Ostwald ripening (phase coarsening) \cite{wangb1}, grain growth \cite{Fradkov94}, spinodal decomposition \cite{YOono88}, and solidification \cite{WKurz21}. In 1961, Lifshitz and Slyozov \cite{ls1} published their seminal theory on kinetics of diffusion-controlled phase coarsening, i.e., LS theory. The LS theory, however, is strictly valid in the case of extremely small volume fractions, i.e., $V_V \approx 0$. In the dilute limit, LS theory predicts the well-known power-law coarsening relation: 
%\vspace{-5mm}
\begin{eqnarray}
\langle{R(t)}\rangle^3 - \langle{R(t_0)}\rangle^3   = K_{LS} t,
\label{growthlaw}                                                               
\end{eqnarray}
%\vspace{-5mm}
\noindent where $\langle{R(t)}\rangle$ and  $\langle{R(t_0)}\rangle$ represent the average particle radius within a coarsening system at time $t$ and at the start of coarsening, $t=0$, respectively. $K_{LS}$ is the coarsening rate constant. At finite particle volume fractions, experimental particle-size distributions and coarsening rates can deviate from the dilute-limit LS predictions.

Wang and coauthors \cite{KGWang06,KGWang08} developed a diffusion screening theory that accounts for the effects of non-zero particle volume fractions on phase coarsening. The resulting coarsening relation can be written as 

\begin{equation}
\langle{R(t)}\rangle^3 - \langle{R(t_0)}\rangle^3   = K(V_V)t,
\label{Wanggrowth}
\end{equation}
where $K(V_V)$ is the coarsening rate constant at volume fraction $V_V$. The relative coarsening rate $K(V_V)/K_{LS}$ depends explicitly on the particle volume fraction and may be approximated as
\begin{equation}
\frac{K (V_V)}{K_{LS}}\!\approx\!\frac{27}{4}\!\!
\left [\!\frac{2\!-\!(1-\sqrt{3V_V})\!\!\left(\!1\!-\!\frac{1}{\sqrt{3V_V}} \!+\!
\sqrt{\frac{1}{3V_V}\!+\!
\frac{1}{\sqrt{\!3V_V}}+1}\right)} {\left[1-\frac{1}{\sqrt{3V_V}} \!+\!
\sqrt{\!\frac{1}{3V_V}\!+\!\frac{1}{\sqrt{3V_V}}\!+\!1}\right]^3}\!\right] \!.
\label{RCR-1}
\end{equation} 
Although Eq. (\ref{RCR-1}) has a complicated dependence on the precipitate volume fraction, the relative coarsening rate $K(V_V)/K_{LS}$ is approximately linear in $\sqrt{V_V}$ over the range considered. 

The PSD in diffusion screening theory, $G(\rho)$, can be calculated as
\begin{equation} G(\rho)=\frac{A}{d\rho/d\tau}\exp\left
[3\int_0^{\rho}\frac{d\rho}{d\rho/d\tau} \right ], \label{3.5}
\end{equation}
where $A$ is the normalization constant and $\rho = \frac{R}{R_c}$. The scaled growth rate, based on Eq. (\ref{3.5}), $d\rho/d\tau$, is written as
\begin{equation}
\frac{d\rho}{d\tau}=\frac{1}{K_c}\left(\frac{2(\rho-1)}{\rho^2(1-\rho/\rho_D)}\right)-\rho,
\label{NGR}
\end{equation}
where $K_c=dR_c^3/3dt$, $\tau=lnR_c^3/3$, and $\rho_D=R_D/R_c$ \cite{KGWang06}. 
The PSDs for different volume fractions can be obtained by numerically calculating Eq. (\ref{3.5}). 

Dendritic growth, in contrast, involves the coupling of interface motion, interfacial anisotropy, and thermal transport, leading to complex crystal growth patterns and secondary branching. Phase coarsening and dendritic growth therefore provide two distinct examples of coupled microstructure evolution for evaluating spatiotemporal prediction models.

Phase-field methods have emerged as one of the most powerful computational frameworks for simulating microstructural dynamics. They have been broadly applied to investigate various important evolving microstructures that occur in phase coarsening \cite{KGWang10} and solidification \cite{YZhao19}. These methods represent microstructures as continuous fields and describe their evolution using nonlinear partial differential equations (PDEs). By capturing complex interfacial phenomena and topological transitions, phase-field models provide high-fidelity insights into processes such as phase coarsening and dendritic growth. However, this accuracy comes at a high computational cost, as phase-field simulations often require solving coupled PDEs over fine spatial and temporal resolutions.

Traditionally, researchers have focused on high-performance computing (HPC) architectures \cite{shimokawabe2011peta,hunter2011large,vondrous2014parallel,HuiY,EMiy,XShi} and advanced numerical techniques to mitigate this computational burden  \cite{DJSeo,TMur,QDu}. 
Despite these approaches, achieving a practical balance between accuracy and computational efficiency remains a major bottleneck, particularly for applications requiring repeated simulations, large-scale three-dimensional (3D) simulations,  parameter sweeps, or long-time evolution. These limitations have motivated the exploration of data-driven surrogate models as complementary tools for accelerating microstructure evolution prediction. 

In recent years, deep learning (DL) has emerged as a promising approach for accelerating microstructure evolution prediction by learning dynamical behavior from physics-based simulation data \cite{zhang2020machine,DOZapiain,oommen2022learning,hu2022accelerating,yang2021self,farizhandi2023spatiotemporal,ahmad2023accelerating}. Recurrent spatiotemporal models have demonstrated the ability to predict evolving microstructures over multiple time steps, including grain growth, phase separation, and dendritic growth \cite{yang2021self,farizhandi2023spatiotemporal}. Autoencoder-based recurrent models have also been applied to coupled phase-field evolution during Ostwald ripening \cite{GeschHu2025}. Beyond recurrent architectures, neural operators have been investigated for learning microstructure evolution operators \cite{oommen2022learning}, while physics-informed neural networks (PINNs) and graph neural networks (GNNs) offer alternative approaches to incorporating governing physics and representing microstructural interactions \cite{raissi2019physics,qin2024graingnn}. More recently, diffusion-based generative models have been explored for conditional video prediction and probabilistic spatiotemporal forecasting \cite{voleti2022MCVD,cachay2023dyffusion,AlsubaieEtAl2025DiffusionMR}. These models provide a means of representing multiple plausible future trajectories, although iterative sampling can introduce additional computational costs.

Despite their predictive capabilities, recurrent spatiotemporal models require sequential hidden-state updates, which can limit temporal parallelization and increase computational costs. Fully convolutional video prediction architectures, such as SimVP and SimVPv2 \cite{tan2022simvpv2}, offer an alternative by learning spatiotemporal dynamics without recurrent hidden-state propagation. The lightweight network architecture supports efficient blockwise autoregressive forecasting, generating multiple future frames per forward pass while limiting the computational overhead associated with sequential prediction. Fully convolutional spatiotemporal learning has been investigated for grain growth and spinodal decomposition \cite{trimboli2026fully}. Subsequent studies incorporated Cahn--Hilliard (CH) residual regularization to improve physical consistency \cite{TrimboliLiuLi2026PhysicsGuided} and extended the framework to three-dimensional microstructure evolution \cite{TrimboliLiuLi2026_3D}.

Nevertheless, predicting microstructure evolution in coupled phase-field systems presents additional challenges. These systems involve interactions among multiple evolving physical fields, whereas the available observations may contain only a single microstructure field rather than the complete physical state. For phase coarsening, concentration evolution is coupled with grain-orientation fields, while dendritic growth involves coupled phase-field and thermal dynamics. Consequently, \textit{microstructure observations alone may not uniquely characterize the underlying physical state, making history-conditioned prediction particularly important}. Nonlinear interfacial dynamics, particle disappearance, and dendritic branching further complicate long-horizon prediction. Although fully convolutional architectures have demonstrated promising performance in microstructure forecasting, their ability to reproduce the long-term morphological and statistical evolution of coupled phase-field systems from partial physical-state observations remains insufficiently characterized. This motivates a systematic investigation of predictive accuracy, morphological fidelity, long-horizon behavior, and computational efficiency across distinct microstructure evolution processes.

In this work, we investigate a fully convolutional spatiotemporal learning framework based on the SimVPv2 architecture for predicting microstructure evolution in two coupled phase-field systems: phase coarsening and dendritic growth. The non-recurrent framework learns observable microstructure dynamics from single-channel image sequences without requiring the complete coupled physical state as input. Separate models are trained for the two processes, with multiple future frames predicted directly within the trained output horizon and longer horizons evaluated through iterative rollout. Our objective is to assess whether morphology-based spatiotemporal learning can reproduce both spatial evolution and important statistical characteristics of these systems. For phase coarsening, we evaluate particle-size distributions, coarsening statistics, and extended-horizon prediction. For dendritic growth, we examine crystal morphology, geometric descriptors, and skeleton-based branching structures. We further investigate the effects of different forecasting configurations and assess computational efficiency. These experiments characterize the predictive capabilities and limitations of fully convolutional learning across two distinct coupled phase-field systems.

The remainder of this paper is organized as follows. Section 2 briefly describes the phase-field simulations, and Section 3 presents the spatiotemporal learning model. Section 4 details the experimental setup, Section 5 presents the results and discussion, and Section 6 concludes the paper.

\section {Phase-field Method for the Study of Microstructure Evolution }
\label{sec:PFM}
Phase-field methods, developed since the early 1990s, have emerged as one of the most powerful and popular computational tools for simulating microstructure evolution \cite{LQChen02}.  These methods use a diffuse-interface description, where spatial and temporal microstructure evolution is modeled through continuum equations such as the CH nonlinear diffusion equation \cite{JWCahn} and the Allen-Cahn (AC) (or time-dependent Ginzburg-Landau) equation \cite{JWCahn2}.
It has been extensively used to simulate microstructure evolutionary and pattern formation  resulted from phase coarsening \cite{wangb1, KGWang10, KGWang21,KGWang24,allen79}, and solidification \cite{boettinger01,mathiesen2002time}. 

\textit{Phase coarsening:}
For phase coarsening the microstructure consists of crystalline particles of a solid phase, $\beta$, dispersed within their melt, which forms a continuous matrix phase, $\alpha$.  The solubilities---or equilibrium concentrations---for the continuous $\alpha$-matrix phase and the particulate $\beta$ phase are $c_{\alpha}$ and $c_{\beta}$. A two-phase microstructure in a binary system is described in this model by a concentration field variable $c(\vec{{\mathbf r}})$, which represents the spatial distribution of composition in 2D space, and orientation field variables that represent crystalline particles with a given spatial orientation, $\eta_i(\vec{{\mathbf r}}), (i=1,2,..., p)$. These variables evolve continuously in space and may assume values ranging from -1 to 1. All orientation field variables remain zero in the continuous liquid-phase, which itself lacks the long-range order required for meaningful spatial orientation. 

The concentration field, $c(\vec{{\mathbf r}})$, takes the value of  $c_{\alpha}$ anywhere within the matrix phase, and $c_{\beta}$ within second-phase $\beta$ particles. Moreover, $c(\vec{{\mathbf r}})$ attains intermediate values between $c_{\alpha}$ and $c_{\beta}$ at the interfacial region between the melt phase and an adjacent $\beta$ particle. The total free energy of the inhomogeneous 2-phase system can be written as the functional \cite{KGWang10}
\begin{equation} 
F(c, \eta_i)  =\int\left [f_0(c, \eta_i)+ \frac{1}{2}\kappa_c(\nabla c)^2 +
\sum_{i=1}^{p}\frac{1}{2}\kappa_i(\nabla \eta_i)^2 \right]dv.
\label{frenergy}
\end{equation}
The terms $\nabla c$ and $\nabla \eta_i$ are, respectively, gradients of the concentration and orientation fields, and $\kappa_c$ and $\kappa_i$ are their gradient energy coefficients. $f_0$ is the local free energy density defined as follows:
\begin{equation}
 f_0=f_1(c)+ \sum_{i=1}^p f_2(c,\eta_i)+ \sum_{i=1}^p\sum_{j\not=i}^p f_3(\eta_i,\eta_j),
\label{ldensity} 
\end{equation}
where the functions are depicted as:
\begin{equation}
\begin{array}{l}
f_1(c)\equiv-\frac{A}{2}(c-c_m)^2 + \frac{B}{4}(c-c_m)^4 + \frac{E_{\alpha}}{4}(c-c_{\alpha})^4
+ \frac{E_{\beta}}{4}(c-c_{\beta})^4;\\
\\
f_2(c,\eta_i)\equiv-\frac{\gamma}{2}(c - c_{\alpha})^2\eta_i^2+\frac{\delta}{4}\eta_i^4;\\
\\
f_3(\eta_i, \eta_j)\equiv\frac{\epsilon_{ij}}{2}\eta_i^2\eta_j^2.
\end{array}
\label{density} 
\end{equation}  
In addition, $c_m=(c_{\alpha}+ c_{\beta})/2$, and $A, B, E_{\alpha}, E_{\beta}, \gamma, \delta,$ and
$\epsilon_{ij}$ are all phenomenological parameters. These parameters are chosen such that $f_0$ has 2p degenerate minima with equal depth, located at
$(\eta_1, \eta_2,..., \eta_p)=(1,0,...,0), (0,1,...,0),...,(0,0,...,1)$, at the equilibrium concentration $c_{\beta}$. This requirement ensures that each point in space 
belongs to a $\beta$ grain with a given orientation.

The temporal evolution of the composition and orientation field variables are obtained using variational calculus that yields extremals (minima) of the free energy functional, $F(c, \eta_i)$, namely, 
\begin{equation}
\frac{\partial c(\vec{{\mathbf r}},t)}{\partial
t}={\bf\nabla}\left\{{M\bf\nabla}\left [\frac{\delta F} {\delta c(\vec{{\mathbf
r}},t)}\right ]\right\},
\label{CH}
\end{equation} 
and 
\begin{equation}
\frac{\partial \eta_i(\vec{{\mathbf r}},t)}{\partial
t}=-L_i\frac{\delta F} {\delta\eta_i(\vec{{\mathbf r}},t)}
; \qquad i=1,\dots p,
\label{TDGL}
\end{equation}
where $L_i$ and $M$ are kinetic coefficients related to grain boundary mobility and solute diffusion. 

Equation \ref{CH} is CH equation \cite{JWCahn58, allen79}, for conserved field parameters, viz., $c(\vec{{\mathbf r}})$, where mass conservation applies.  Equation \ref{TDGL} is equivalent to the time-dependent Ginzburg-Landau equation, for non-conserved parameters, viz., $\eta_i(\vec{{\mathbf r}})$, for the orientation fields. These equations are solved numerically, with imaging of the particle's orientation field variables $\eta_i(\vec{{\mathbf r}})$ and the system's concentration field $c(\vec{{\mathbf r}})$ that collectively provide the basis for the space-time assembly of phase domains. 

\textit{Solidification:} 
The phase-field model has proven to be a reliable  computational tool to simulate microstructure details of dendritic growth \cite {Kobayashi_93}.
The phase-field model for dendritic growth is used as an example to evaluate our fully convolutional spatiotemporal learning models. The field variables, $p(\vec{{\mathbf r}}, t)$, represent the order parameter at the position $\vec{{\mathbf r}}$ and at time $t$. All field variables are zero in the liquid phase and unity for solid phase. The solid-liquid interface is a transition layer connecting the values $p=0$ and 1. The thickness of the transition layer is small, of order $\epsilon$, where $\epsilon$ is a small parameter. 
To account for interfacial anisotropy, the interface parameter is defined as
\begin{equation}
    \epsilon(\theta)
    = \epsilon_0
    \left[1+\omega\cos\left(n(\theta-\theta_0)\right)\right],
\end{equation}
where
\begin{equation}
    \theta = \operatorname{atan2}(p_y,p_x),
    \qquad
    p_x=\frac{\partial p}{\partial x},
    \qquad
    p_y=\frac{\partial p}{\partial y}.
\end{equation}
Here, $\theta$ denotes the angle between the local interface normal,
defined by the phase-field gradient $\nabla p$, and the positive
$x$-axis. The parameter $\epsilon_0$ is the reference interface
parameter, $\omega$ controls the anisotropy strength, $n$ specifies
the rotational symmetry, and $\theta_0$ determines the reference
crystallographic orientation. In this study, $n=6$ is used to
represent sixfold anisotropy in dendritic growth.

The total energy functional of this inhomogeneous system is written as
\begin{equation} 
F(p, T)  =\int\left [ F_0 (p, T) + \frac{1}{2}\epsilon^2(\nabla p)^2 \right]dv,
\label{frenergy_S}
\end{equation}
where $F_0$ is a double-well potential that is assumed to be of the form,
\begin{equation}
 F_0 (p, m)= \frac{1}{4} p^4 - (\frac{1}{2}-\frac{1}{3}m)p^3 + (\frac{1}{4}-\frac{1}{2}m)p^2.
\label{ldensity} 
\end{equation}
In order to describe the solidification process of pure materials, we must make the parameter $m$ depend on $T$, the temperature, thus, $m = \frac{\alpha}{\pi}arctang[\phi(T_{eq}-T)]$, where $T_{eq}$ is the solid/liquid equilibrium temperature. $\alpha$ and $\phi$ are positive constants. We also consider the temperature field $T(\vec{{\mathbf r}}, t)$ together with the phase-field $p(\vec{{\mathbf r}}, t)$.

The evolution of phase-field is written as: 
\begin{equation}
\tau\frac{\partial p}{\partial
t} = -\frac{\delta F}{\delta p} 
\label{CH_S}
\end{equation} 
where $\tau$ is a small positive constant. 
The equation governing the evolution of the temperature field is derived from the conservation of enthalpy. For simplicity, the heat capacity and the heat conduction coefficient are assumed to be equal in both phases, and the latent heat is independent of the temperature at which solidification occurs. The dimensionless temperature field $ T$ then satisfies the following energy equation:
\begin{equation}
\frac{\partial T}{\partial
t}= \nabla^2 T + K \frac{\partial p}{\partial t},
\label{TDGL_S}
\end{equation}
where $K$ is dimensionless latent heat.
The two equations (\ref{CH_S}) and (\ref{TDGL_S}) are discretized using a
finite difference approximation based upon a mesh with equal grid spacing in both directions, will be solved numerically, and imaging of the phase-field variable forms the basis for the simulated dendritic patterns. 

Although the phase-field simulations evolve multiple coupled physical fields, the spatiotemporal learning models use only single-channel microstructure observations. The remaining physical fields are not supplied directly to the prediction networks, allowing us to investigate morphology-based forecasting from partial physical-state information.

\section{Spatiotemporal Deep Learning for Microstructure Evolution Prediction }
\label{sec:DLM}
%Model of Deep  Learning and Analysis Methods

\begin{figure}[t]
    \centering
    \includegraphics[width=0.95\linewidth]{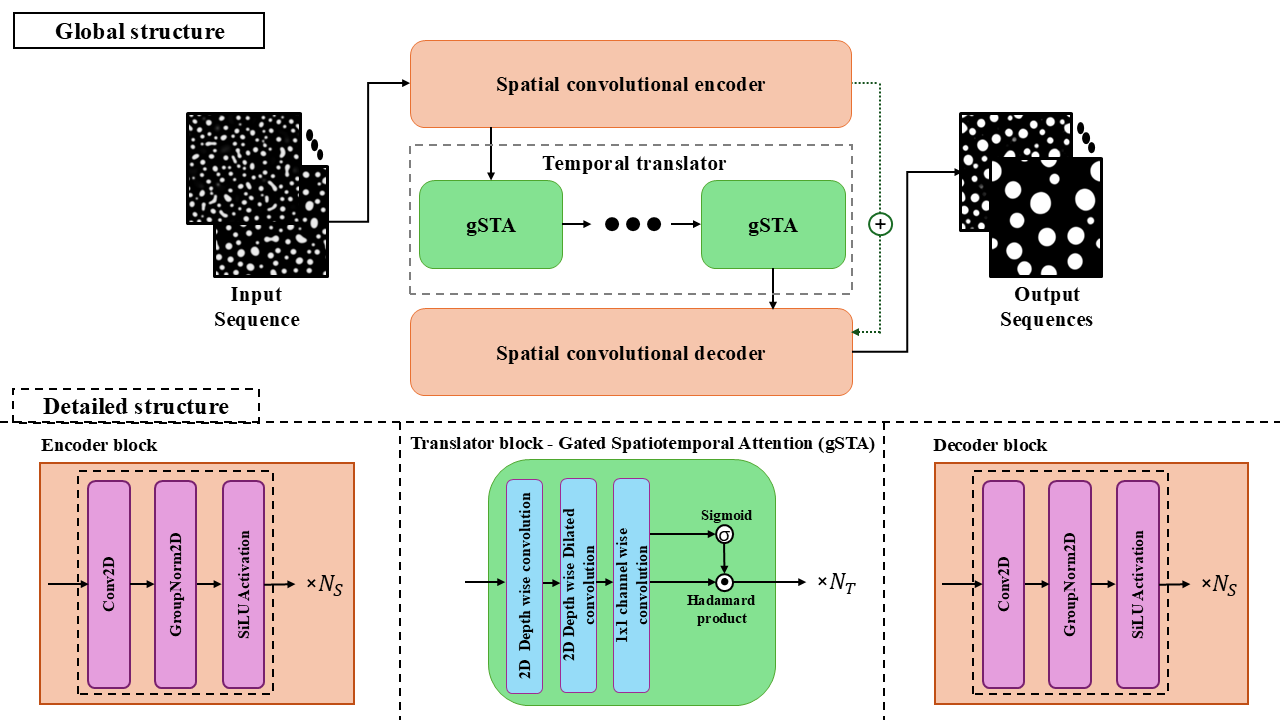}
    \caption{Architecture of the proposed spatiotemporal learning framework. An input sequence consisting of $\mathcal{T}$ microstructure frames are processed through the spatial encoder, consisting of $N_S$ blocks. The encoder extracts latent spatial features from the input sequence; downsampling occurs every two convolutional blocks. These features are then processed by the temporal translator composed of $N_T$ gated spatiotemporal attention (gSTA) blocks. The gSTA blocks employ depthwise, dilated depthwise, and pointwise convolutions with a sigmoid-gated feature modulation mechanism. The spatial decoder reconstructs the predicted output sequence from the translated latent representations with $N_S$ blocks; upsampling occurs every two convolutional blocks. From the decoder, the future microstructure is forecast for future time steps $\mathcal{T}+1$ to $\mathcal{T}+T'$.}
    \label{fig:placeholder}
\end{figure}

The coupled phase-field models described in Section~\ref{sec:PFM}
provide a physics-based description of microstructure evolution
during phase coarsening and dendritic solidification. However,
numerical integration of the governing equations can be
computationally expensive, particularly for long-time simulations.
Here, we formulate microstructure evolution prediction as a
spatiotemporal learning problem, in which future microstructure
configurations are predicted directly from a sequence of
observed states without numerically solving the coupled
governing equations during inference.

\subsection{Problem Formulation}

Given a sequence of observed microstructure images,
$\mathcal{X}^{1:\mathcal{T}} =
\{x^1,x^2,\ldots,x^{\mathcal{T}}\}$,
the objective is to predict the subsequent $T'$ frames,
$\mathcal{Y}^{1:T'} =
\{x^{\mathcal{T}+1},\ldots,x^{\mathcal{T}+T'}\}$,
where $x^t\in\mathbb{R}^{H\times W}$ represents a
microstructure snapshot at time $t$. Here, $H$ and $W$
denote the spatial dimensions of the computational domain.
Each image represents a single observable microstructure
field, rather than the complete state of the coupled
phase-field system. We seek a predictive mapping $F_\Theta$, parameterized by
learnable weights $\Theta$, such that
\begin{equation}
\hat{\mathcal{Y}}^{1:T'}
=
F_\Theta(\mathcal{X}^{1:\mathcal{T}}),
\end{equation}
where $\hat{\mathcal{Y}}^{1:T'}$ denotes the predicted
future sequence. The model therefore learns a
history-conditioned approximation of the observable
microstructure dynamics from phase-field simulation data. 
Let $\mathbf{z}^{t}$ denote the complete state of the coupled
phase-field system, and let 
   $ x^{t} = \mathcal{H}(\mathbf{z}^{t})$
represent the observable microstructure field, where
$\mathcal{H}$ denotes the observation operator.
The prediction model uses only the observation history
$\mathcal{X}^{1:T}$, without direct access to the remaining
physical state variables.

\subsection{Network Architecture for Spatiotemporal Prediction}

We adopt the fully convolutional SimVPv2 architecture
\cite{tan2022simvpv2}, which has been previously investigated
for microstructure evolution prediction
\cite{trimboli2026fully}. The network consists of three
components: a spatial encoder, a temporal translator, and a
spatial decoder, as illustrated in Fig.~\ref{fig:placeholder}.
The encoder extracts spatial features from the observed
microstructure sequence, while the temporal translator
learns their evolution through gated spatiotemporal
attention (gSTA) blocks. These blocks employ depthwise,
dilated depthwise, and pointwise convolutions with sigmoid
gating to modulate spatiotemporal feature interactions.
The decoder generates the predicted microstructure
sequence from the resulting latent representations.

Different from recurrent architectures, the fully convolutional
framework predicts multiple future frames, of length $\mathcal{T}$, simultaneously within a
single forward pass without sequential hidden-state
updates. In this study, separate models are trained for
phase coarsening and dendritic solidification using
single-channel microstructure sequences as input. The
underlying coupled physical fields are not provided to
the prediction networks. Detailed descriptions of the
network architecture and its application to microstructure
evolution can be found in
\cite{tan2022simvpv2,trimboli2026fully}.

\subsection{Training Strategy and Loss Function}

The models are trained using input--output sequences
generated from the phase-field simulations described
in Section~\ref{sec:PFM}. Each training sample consists
of $\mathcal{T}$ observed frames and the subsequent
$T'$ target frames. Training is performed through
direct multi-frame supervision without requiring
additional physical fields or explicit governing-equation
constraints in the loss function. The network parameters are optimized by minimizing
the mean-squared error (MSE) between the predicted
and reference microstructure sequences:
\begin{equation}
\mathcal{L}_{\mathrm{MSE}}
=
\frac{1}{T' H W}
\sum_{t=1}^{T'}
\left\|
\hat{x}^{\mathcal{T}+t}
-
x^{\mathcal{T}+t}
\right\|_F^2,
\end{equation}
where $\hat{x}^{\mathcal{T}+t}$ and
$x^{\mathcal{T}+t}$ denote the predicted and
reference microstructure fields, respectively.

The model directly predicts $T'$ future frames
from $\mathcal{T}$ observed frames. Forecasting
beyond the trained output horizon is performed
through blockwise autoregressive rollout, in which
the most recent $\mathcal{T}$ predicted frames
are used to generate subsequent future frames.
This strategy exposes the model to its own predictions, 
encouraging robustness against accumulated errors 
and improved representation of long-term microstructural 
dynamics. The specific training configurations
and inference procedures are described in Section~4.

\section{Experimental Setup}     
\label{sec:exp}

\subsection{Phase-Field Simulation Data}

Two distinct microstructural evolution processes are considered in this study: Phase Coarsening and Dendritic Growth. The corresponding datasets have their generation procedures described in the following sections.

\subsubsection{Phase Coarsening}
A total of 200 independent phase-field simulations were performed to facilitate this research, using a 2D phase-field model developed in Section \ref{sec:PFM} and executed in Python/NumPy. Each individual simulation was conducted on a size of $256 \times 256$ with periodic boundary conditions. The number of orientation field variable is $N_G = 30$, which represents polycrystalline grain structures.

The parameters in Eqs. (\ref{frenergy}) to (\ref{TDGL}) are chosen as follows:
$A = 1.0$, $B = 4.94$, $E_\alpha=1.23$, $E_\beta = 0.1$, $C_m = 0.5$, $c_\alpha = 0.05$, $c_\beta = 0.95$, $k_c = 10.0$, $k_i = 10.0$, $\gamma = 1.23$, $\delta = 1.0$, $\epsilon_{ij} = 3.0$, $D = 1.0$, and $L = 1.0$. The initial conditions were generated using a two-step procedure: the composition field was generated by thresholding a Gaussian-smoothed random field into a sharp two-phase structure with a $\beta$-phase area fraction of 0.15, giving an average concentration of $c_{av} = 0.15$; and the orientation field was generated by assigning random grain labels to the $N_G$ orientation variables and applying a $3 \times 3$ periodic majority filter iteratively (8 iterations) to produce the blocky, polycrystalline grain morphology characteristic of the Fortran-legacy phase-field initial state conditions. The initial concentration field is constructed using binary values of $c=[0,1]$. The simulation is tasked to numerically solve the governing equations (\ref{CH}) and (\ref{TDGL}) using an explicit Euler method with a time step $\Delta t = 0.1$ and grid spacing of $\Delta x = 2.0$. The Laplacian is discretized with an isotropic nine-point stencil, $\nabla_h^2\psi = [0.5\,(\sum_{\text{nn}}\psi - 4\psi) + 0.25\,(\sum_{\text{diag}}\psi - 4\psi)]/\Delta x^2$, where the sums run over the four nearest and four diagonal neighbors. The maximum eigenvalue magnitude of this operator is $4/\Delta x^2$, half that of the conventional five-point stencil. A von Neumann analysis of the linearized Cahn--Hilliard equation then gives an explicit stability limit of $\Delta t \lesssim 0.135$ over the relevant composition range, so the chosen time step $\Delta t = 0.1$ satisfies the stability condition. To verify temporal convergence, a representative simulation was repeated from the same initial condition with $\Delta t = 0.1$, $0.05$, and $0.025$ up to $t = 3{,}000$. The relative $L_2$ difference in the concentration field with respect to the $\Delta t = 0.025$ solution was $7.4 \times 10^{-4}$ for $\Delta t = 0.1$ and $2.1 \times 10^{-4}$ for $\Delta t = 0.05$, with an observed convergence order of 1.3, consistent with the first-order explicit Euler scheme. For all time steps, the mean concentration was conserved to machine precision (deviations below $10^{-16}$), and for $\Delta t = 0.1$ the total free energy, including the gradient energy contribution, decreased monotonically.

The 200 simulations used for model training, validation, and testing were each run to a total simulation time of $t = 30{,}000$ (300,000 time steps), with microstructure snapshots recorded every 2000 time steps, giving up to 150 frames per trajectory. In addition, a separate set of 50 simulations was generated using the same parameters and initialization procedure but run to $t = 50{,}000$ (500,000 time steps), yielding 250 frames per trajectory; this set was used only for testing. Across all simulations, the random seed was changed to produce statistically distinct initial microstructures, producing a varied set of grain coarsening trajectories for model training and evaluation.

\subsubsection{Dendritic Growth}
The training and evolution data are from the published phase-field-simulation datasets \cite{yang2021selfsupervised}, which provide ground-truth microstructure evolution for dendritic growth. The phase-field model for dendritic solidification in a pure material was originally proposed by Kobayashi \cite{Kobayashi_93}.
The details on the free energy and governing equations for the phase-field simulation are described in Section \ref{sec:PFM}. All the dimensionless parameters in Eqs. (\ref{frenergy_S}) to (\ref{TDGL_S}) are chosen as follows: $\alpha = 0.9$, $\phi = 10$, $T_{\text{eq}} = 1$, $\tau = 0.001$, $\epsilon_0 = 0.01$, $\omega = 0.03$. $K$ and $\theta_0$ are varied between (1.2,2) and (0, $\pi/3$) respectively. The system had a uniform initial temperature in the domain, i.e. $T(t=0, x,y) =0 $. The Eqs. (\ref{CH_S}) and (\ref{TDGL_S}) were numerically integrated  with a variable-order backward differentiation formula (BDF) solver in COMSOL Multiphysics, with a spatial mesh spacing of $\Delta x = 1$ and an average time step of $\Delta t = 5.7 \times 10^{-4}$. Output frames were saved at regular time intervals of $0.004$, corresponding to roughly seven solver time steps between successive frames.

\subsection{Data Preparation and Preprocessing}
\label{sec:DataPre}
All input microstructure sequences are represented as tensors of shape
$\mathbb{R}^{B \times \mathcal{T} \times C \times H \times W}$,
with corresponding target sequences of shape
$\mathbb{R}^{B \times T' \times C \times H \times W}$,
where $B$ denotes the batch size, $\mathcal{T}$ and $T'$ are the numbers of
input and target frames, respectively, $C$ is the number of image
channels, and $H$ and $W$ denote the spatial dimensions.
Since the microstructure images are grayscale, $C=1$ throughout
this work. 
For phase coarsening, only the concentration field
$c(\mathbf{r},t)$ is used as the observable input,
while the orientation fields
$\{\eta_i(\mathbf{r},t)\}_{i=1}^{N_G}$ are not
provided to the prediction model. For dendritic
solidification, the phase-field order parameter
$p(\mathbf{r},t)$ is used as the observable input,
whereas the coupled temperature field
$T(\mathbf{r},t)$ remains unobserved.
Thus, partial physical-state observations refer
to the availability of only one field from the
underlying coupled phase-field system, rather
than incomplete spatial measurements. 
To ensure independence between training, testing, and validation
data, simulation trajectories are partitioned into non-overlapping
subsets before constructing input--output samples. Sliding windows
are then generated independently within each trajectory using a
stride of $S=5$ frames. For a trajectory containing $L_i$ frames,
the number of samples is given by
$N_i =
\left\lfloor
\frac{L_i-(\mathcal{T}+T')}{S}
\right\rfloor+1$. 
The total number of samples in each subset is obtained by summing
$N_i$ over its constituent trajectories.

For the \textit{phase coarsening} dataset, 200 independent
phase-field simulation trajectories were generated, each containing
between 118 and 150 frames at a spatial resolution of
$256 \times 256$. The trajectories were divided sequentially,
without shuffling, into 160 training trajectories (80\%),
20 testing trajectories (10\%), and 20 validation trajectories
(10\%). Two prediction configurations were considered:
$\mathcal{T}=10$ input frames with $T'=50$ target frames
($10 \rightarrow 50$), and $\mathcal{T}=10$ input frames with $T'=10$
target frames ($10 \rightarrow 10$), corresponding to temporal
windows of 60 and 20 frames, respectively. With these configurations, we gather 2{,}849/360/356 unique training/validation/testing samples along a temporal window of 60, and 4{,}137/514/514 unique training/validation/testing samples along a temporal window of 20.

To evaluate long-horizon prediction, an additional set of
50 independent phase-field simulations was generated using
the same governing equations, physical parameters, and
initialization procedure, but with different random seeds.
Each simulation was run for 500,000 time steps, yielding
250 microstructure frames. These trajectories were entirely
excluded from model training and validation and were used
exclusively for the $10 \rightarrow 240$ and
$5 \rightarrow 245$ forecasting experiments.

The network was trained using a fixed input length of $\mathcal{T}=10$
frames. For the $5 \rightarrow 245$ experiment, five zero-valued
frames were prepended to the five observed frames to match the
required input length, without modifying the network architecture
or retraining the model. For forecasting horizons exceeding the
trained output length $T'$, a blockwise autoregressive rollout
strategy was deployed. Specifically, the last $\mathcal{T}=10$ predicted
frames were used as input to generate the next sequence of $T'$
future frames. This process was repeated until the desired
forecasting horizon was reached, with the final sequence truncated
when necessary. Although this strategy enables extended
forecasting, prediction errors may accumulate across successive
rollout steps.

For \textit{dendritic growth}, the dataset consists of 940 training, 60 validation, and 100 independent testing trajectories, each containing 100 frames at a spatial resolution of $64 \times 64$. Using $\tilde{T}=10$ input frames, $T'=50$ target frames, and a sliding-window stride of $S=5$, we obtained 8{,}460 training, 540 validation, and 900 testing samples. All samples were generated within individual trajectories, ensuring independence between the three datasets.

\subsection{Training and Inference Configuration }

The spatial encoder and decoder consist of four spatial attention blocks with 64 hidden channels, while the temporal translator uses 8 temporal attention blocks with 256 hidden channels. The temporal module is given greater capacity than the spatial module since predicting far into the future is inherently more difficult than reconstructing spatial structure, requiring the network to capture cumulative, nonlinear evolution over time. All models are trained with a learning rate of $1e-4$, optimized with Adam, with no weight decay deployed. Training was carried out for up to 200 epochs with a batch size of 1 across all experimental setups, spanning phase coarsening at $256 \times 256$ resolution and dendritic growth at $64 \times 64$ resolution. The total training time was approximately 93.7 hours for the phase coarsening model and 160 hours for the dendritic growth model. Inference required approximately 1 minute 28 seconds for the phase coarsening model and 1 minute 10 seconds for the dendritic growth model. All experiments were conducted on the AI Panther HPC cluster at the Florida Institute of Technology.

\subsection{Evaluation Metrics}

The accuracy of predicted microstructure evolution via DL can be assessed by the pixel-wise comparison between ground truth and prediction. In order to quantitatively compare between predictions and ground truth in microstructure evolution, we will use the following statistical measurements, root-mean-square error (RMSE) and structure similarity index measure (SSIM) \cite{ZWang04} to the microstructures from both predictions and ground truth.  

In addition, for phase coarsening, specifically, we calculate a statistical distribution function, i.e. the PSD. We compare the PSDs between the predicted results and the ground truth. The gray-scale microstructure images were converted to binary images using Otsu's automatic thresholding algorithm. Each particle and its equivalent radius is calculated by using following equation: 
\begin{equation}
    R = \sqrt{\frac{S_0}{\pi}},
    \label{eq:example_equation}
\end{equation}
where $S_0$ and $R$ are the area of a particle, and its equivalent radius of the particle, respectively. The radii are normalized by the average radius of all particles as follows:  
 \begin{equation}
    \rho = \frac{R}{\langle R \rangle}
    \label{eqn:density_ratio}
\end{equation}
The scaled PSD was estimated using Gaussian kernel density estimation (KDE) with a bandwidth of 0.1. KDE was computed at 100 evenly spaced points spanning the observed range of scaled radii. This analysis was applied to both ground truth and predicted microstructure images at each time step in both experiments. Finally, the scaled PSD is plotted in following figures. The mean of the cubed radius, $\langle R^{3} \rangle$, is calculated at every timestep across all tested samples. Its temporal evolution is examined to assess the linear coarsening behavior predicted by LS theory \ref{growthlaw} under self-similar particle growth.

\section{Results and Discussion}
\label{sec:res}
\begin{comment}
\end{comment}

We have applied phase-field simulations to generate sequences of microstructure images from phase coarsening and dendritic crystal growth. We evaluate the proposed fully convolutional spatiotemporal framework on microstructure evolution occurring in phase coarsening and dendritic crystal growth. The evaluation is structured to examine short-term prediction accuracy, long-horizon extrapolation performance, and the extent to which key physics-based statistical properties are preserved throughout the predictions. The results for phase coarsening are presented first, followed by those for dendritic crystal growth.

\subsection{Phase Coarsening}

We have evaluated the trained models on phase coarsening simulations at $256 \times 256$ resolution across four evaluation scenarios, using two model variants: one trained with an input length of 10 and output length of 50 (10$\rightarrow$50), and another trained with an input length of 10 and output length of 10 (10$\rightarrow$10).

For the 10$\rightarrow$50 model, we have conducted three test scenarios. The first reflects the original training setup, forecasting 50 future frames from 10 observed frames (10$\rightarrow$50), and is used mainly to examine how well the model generalizes to the target resolution. In the second scenario, we push the forecasting horizon considerably further, generating 240 future frames from the same 10-frame input (10$\rightarrow$240) via an iterative roll-out strategy, where the ten most recently predicted frames are fed back as input to generate subsequent predictions. The third scenario probes the model's behavior when only limited temporal context is available, forecasting 245 future frames from just 5 input frames (5$\rightarrow$245); to accommodate the model's expected input length, the sequence is padded with 5 leading zero-valued frames.

 For the 10$\rightarrow$10 model, we evaluate its ability to extrapolate beyond its trained forecasting horizon by predicting 50 future frames from the same 10 input frames (10$\rightarrow$50), applying the same iterative roll-out strategy used above, where predicted frames are recursively fed back as input to reach the extended horizon.

To quantify prediction quality across all scenarios, we compute RMSE and SSIM at every frame throughout each sequence. However, since phase coarsening follows curvature-driven dynamics with characteristic statistical scaling behavior, these pixel-based metrics may not fully capture whether the predicted evolution remains physically meaningful. To account for this, we further analyze the PSD from the predicted frames and compare it to that from the ground-truth. Together, these metrics allow us to evaluate both the numerical accuracy and the physical plausibility of the predicted microstructure evolution.

\begin{figure}
\centering
\includegraphics[width=0.95\linewidth]{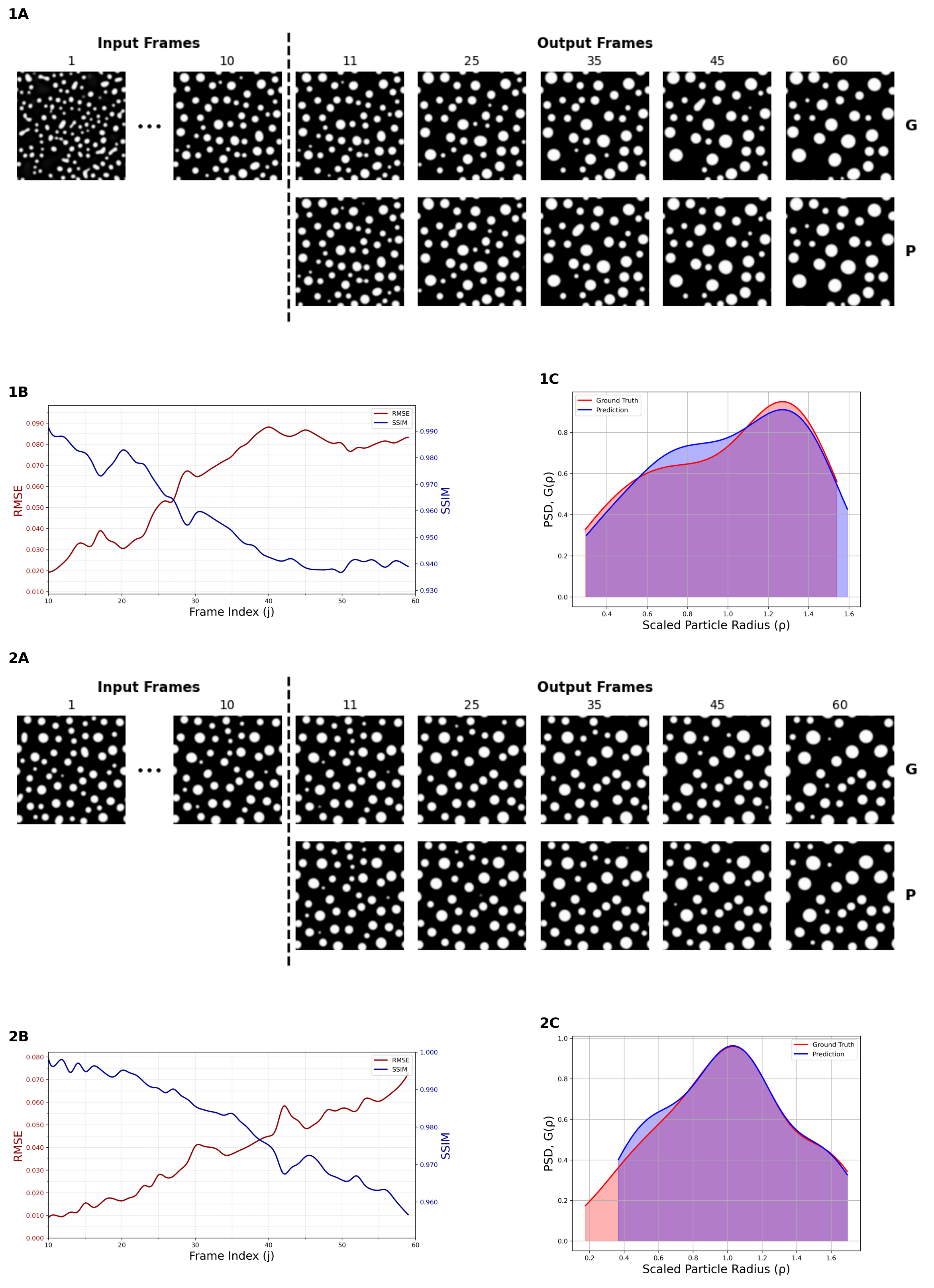}
\caption{Phase coarsening prediction using the 10$\rightarrow$50 model, evaluated on the 10$\rightarrow$50 test task. Two representative test samples are displayed (numerically indexed). (A) Predicted versus ground-truth microstructures at $t = 11, 25, 35, 45,$ and $60$; (B) RMSE and SSIM computed at each frame across the prediction horizon; (C) PSDs of the prediction and ground truth at $t = 60$.}

\label{fig2}

\end{figure}

\begin{figure}
\centering
\includegraphics[width=0.95\linewidth]{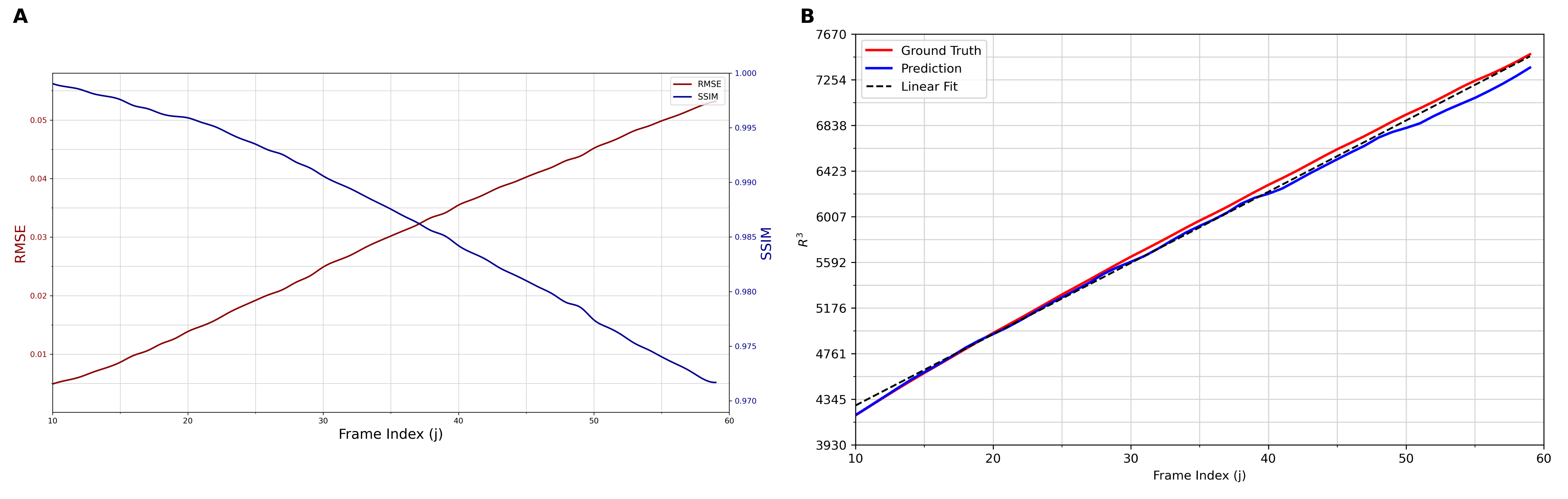}

\caption{Accuracy metrics for phase coarsening prediction using the 10$\rightarrow$50 model, evaluated on the 10$\rightarrow$50 test task: (A) RMSE (red) and SSIM (blue) of the predictions as a function of frame index $j$; (B) temporal evolution of the average cubed particle radius, $\langle R^3\rangle$, extracted from the predicted and ground-truth microstructural sequences at each frame, together with the corresponding linear fit.}

\label{fig3}
\end{figure}

\subsubsection{Predicting 50 Frames from 10 Input Frames (10$\rightarrow$50)}

For the 10$\rightarrow$50 task, the trained model is evaluated on the test samples, and two representative cases are illustrated in Fig.~\ref{fig2}. To keep the visualization compact, only the input frames at $t=1$ and $t=10$ are shown, while the predicted and ground-truth outputs are displayed at $t=11, 25, 35, 45,$ and $60$ (Figs.~\ref{fig2}.1.A and \ref{fig2}.2.A). These frames show that the smaller particles gradually shrink and vanish, while the larger particles continue to grow, which is characteristic of the phase coarsening process. The predicted frames align closely with the ground truth across the entire forecast horizon, from early through later time steps, with only minor pixel-level deviations observed throughout.

Figs.~\ref{fig2}.1.B and \ref{fig2}.2.B show the frame-wise RMSE and SSIM across the prediction horizon. In both examples, the pixel-wise error remains low, with RMSE staying below 0.09 and SSIM above 0.93 for the entire forecast window. Beyond pixel-level agreement, Figs.~\ref{fig2}.1.C and \ref{fig2}.2.C compare the PSDs of the predicted and ground-truth microstructures at $t=60$. The predicted PSDs are in good agreement with those of the ground truth for both samples, indicating that the model captures the coarsening-driven evolution of particle sizes even without direct access to the governing physical equations.

Fig.~\ref{fig3} summarizes the results aggregated across all test samples. Fig.~\ref{fig3}.A shows the mean RMSE and SSIM over the test set, reflecting consistently strong performance on average. Fig.~\ref{fig3}.B compares the temporal evolution of the average cubed particle radius, $\langle R^3\rangle$, between the predicted and ground-truth sequences, together with a linear fit. The close agreement between these statistics suggests that the model reproduces not only the visual appearance of the microstructures but also the coarsening behavior of the ground truth.

The close agreement in the predicted microstructures, together with the low RMSE, high SSIM, and closely matched PSDs at the final predicted frame, demonstrates the model's ability to produce accurate forecasts of the phase coarsening process that are consistent with the ground-truth simulations, with both training and evaluation performed at $256 \times 256$ resolution.

\subsubsection{Predicting 240 Frames from 10 Input Frames (10$\rightarrow$240)}

\begin{figure}
\centering
\includegraphics[width=0.95\linewidth]{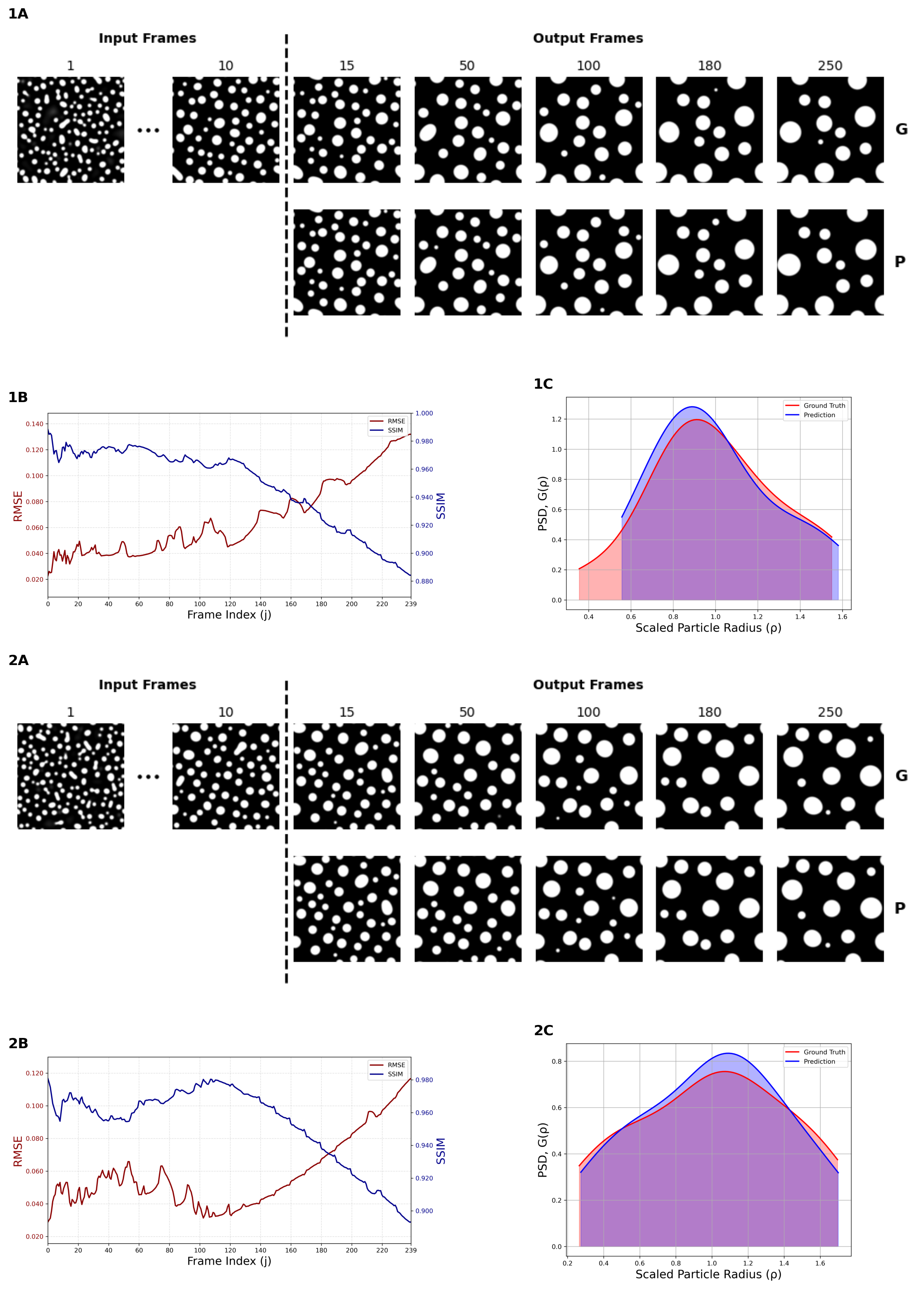}

\caption{Phase coarsening prediction using the 10$\rightarrow$50 model, evaluated on the 10$\rightarrow$240 test task. Two representative test samples are displayed (numerically indexed). (A) Predicted versus ground-truth microstructures at $t = 15, 50, 100, 180,$ and $250$; (B) RMSE and SSIM computed at each frame across the prediction horizon; (C) PSDs of the prediction and ground truth at $t = 250$.}
\label{fig4}
\end{figure}

For the 10$\rightarrow$240 task, we evaluate the trained model on 50 test samples using iterative roll-out to extend the prediction horizon beyond the nominal 50-frame output length. Two representative examples are shown in Fig.~\ref{fig4}. For compact visualization, the input sequence is displayed at $t=1$ and $t=10$, while the predicted and ground-truth outputs are shown at $t=15, 50, 100, 180,$ and $250$ (Figs.~\ref{fig4}.1.A and \ref{fig4}.2.A). Across these timesteps, the characteristic signature of phase coarsening is clearly visible, with smaller particles progressively shrinking and disappearing while larger particles continue to grow, and the predicted sequences closely reproduce this evolution alongside the ground truth. The predicted frames align closely with the ground truth across the entire forecast horizon, from early through later time steps, with only minor pixel-level deviations observed throughout. Figs.~\ref{fig4}.1.B and \ref{fig4}.2.B present the frame-wise RMSE and SSIM, where RMSE remains below 0.14 and SSIM above 0.88 for both samples. Beyond pixel-level agreement, Figs.~\ref{fig4}.1.C and \ref{fig4}.2.C compare the PSDs of the predicted and ground-truth microstructures at $t=250$. The predicted PSDs are in good agreement with those of the ground truth for both samples, indicating that the model captures the coarsening-driven evolution of particle sizes even without direct access to the governing physical equations.

\begin{figure}
\centering
\includegraphics[width=0.95\linewidth]{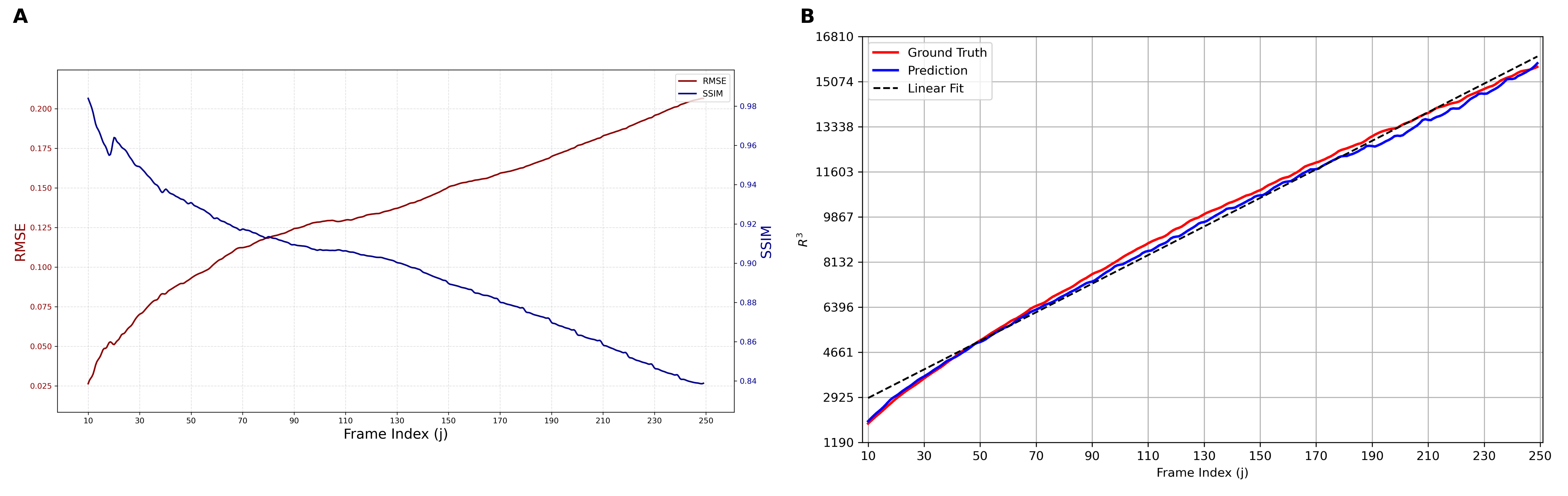}
\caption{Accuracy metrics for phase coarsening prediction using the 10$\rightarrow$50 model, evaluated on the 10$\rightarrow$240 test task: (A) RMSE (red) and SSIM (blue) of the predictions as a function of frame index $j$; (B) temporal evolution of the average cubed particle radius, $\langle R^3\rangle$, extracted from the predicted and ground-truth microstructural sequences at each frame, together with the corresponding linear fit.}
\label{fig5}
\end{figure}

Fig.~\ref{fig5} summarizes the prediction performance across the 50 independent test trajectories. As shown in Fig.~\ref{fig5}.A, RMSE increases and SSIM decreases with the forecasting horizon, indicating the accumulation of spatial prediction errors during iterative roll-out. Nevertheless, the predicted microstructures continue to exhibit the characteristic coarsening behavior of particle growth and disappearance. Fig.~\ref{fig5}.B further compares the temporal evolution of the average cubed particle radius, $\langle R^3\rangle$, between the predictions and the ground truth. Despite the increasing pixel-wise errors, the predicted statistic follows the overall trend of the ground truth. These results suggest that the model can capture important statistical characteristics of phase coarsening over extended prediction horizons, even as spatial accuracy gradually deteriorates.

\subsubsection{Predicting 245 Frames from 5 Input Frames (5$\rightarrow$245)}

\begin{figure}
\centering
\includegraphics[width=0.95\linewidth]{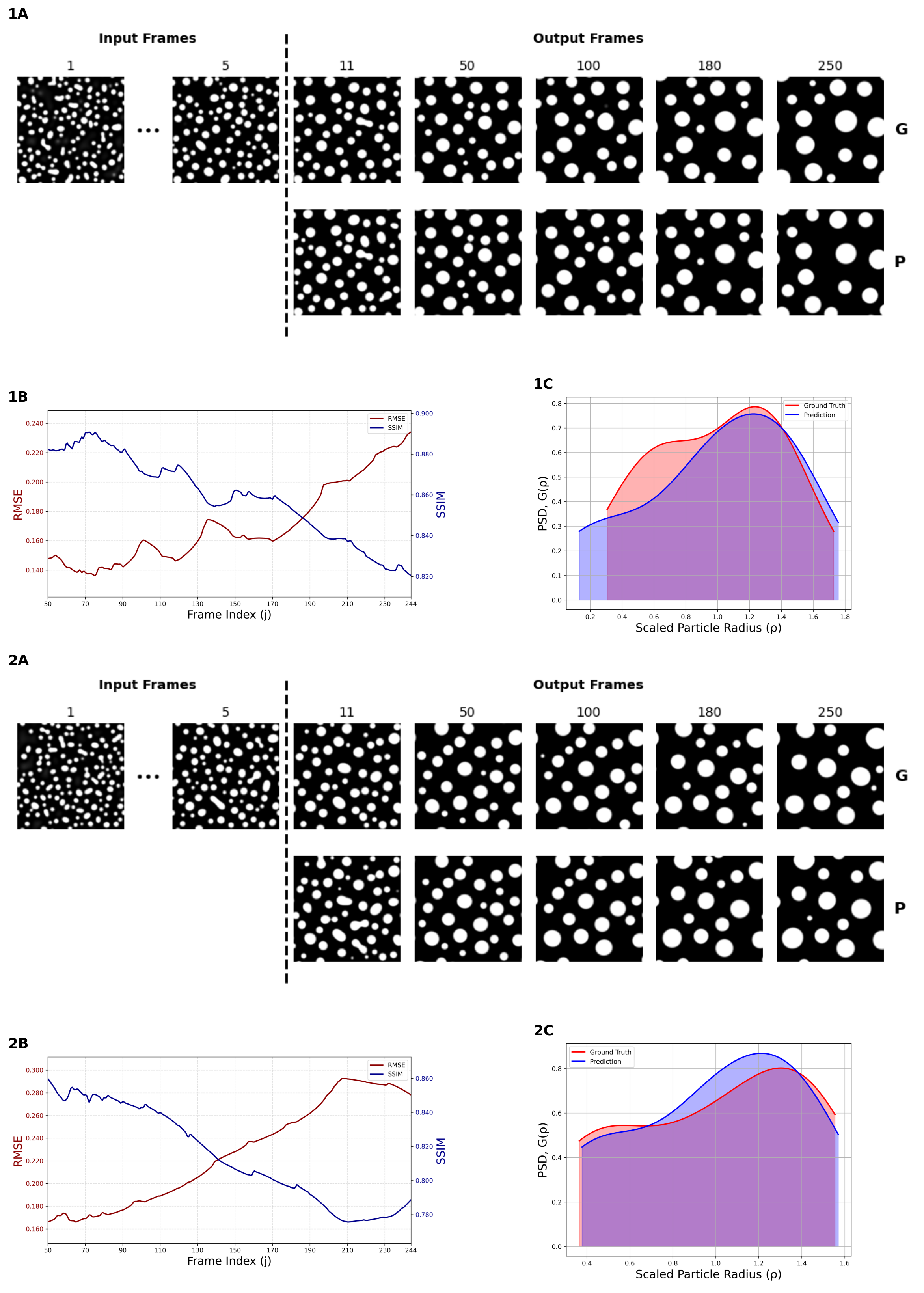}
\caption{Phase coarsening prediction using the 10$\rightarrow$50 model, evaluated on the 5$\rightarrow$245 test task. Two representative test samples are displayed (numerically indexed). (A) Predicted versus ground-truth microstructures at $t = 11, 50, 100, 180,$ and $250$; (B) RMSE and SSIM computed at each frame across the prediction horizon; (C) PSDs of the prediction and ground truth at $t = 250$.}
\label{fig6}
\end{figure}

For the 5$\rightarrow$245 task, we evaluate the model on 50 test samples to assess robustness under reduced temporal context. Two representative examples are shown in Fig.~\ref{fig6}. For compact visualization, the input sequence is displayed at $t=1$ and $t=5$, while the predicted and ground-truth outputs are shown at $t=11, 50, 100, 180,$ and $250$ (Figs.~\ref{fig6}.1.A and \ref{fig6}.2.A). The predicted sequences capture the progressive coarsening of the microstructure over this extended horizon, with finer particles diminishing in size and eventually disappearing into the surrounding phase while coarser particles continue to expand, consistent with the trend observed in the ground truth. Despite the reduced input context, the predictions closely match the ground truth in both samples, including at later time steps. Minor differences appear along domain boundaries, but the predicted microstructures closely resemble the ground-truth morphology overall. The RMSE and SSIM results for each sample are shown in Figs.~\ref{fig6}.1.B and \ref{fig6}.2.B, starting from $t=50$ and computed at every frame. For both samples, RMSE stays below 0.30 and SSIM remains above 0.77 across the forecasting horizon, indicating that the predictions remain reasonably accurate during the later stages of evolution. Figs.~\ref{fig6}.1.C and \ref{fig6}.2.C show the PSDs at $t=250$. The predicted distributions closely align with the ground truth, suggesting that the model preserves the underlying statistical characteristics of phase coarsening even with limited temporal context.

\begin{figure}
\centering
\includegraphics[width=0.95\linewidth]{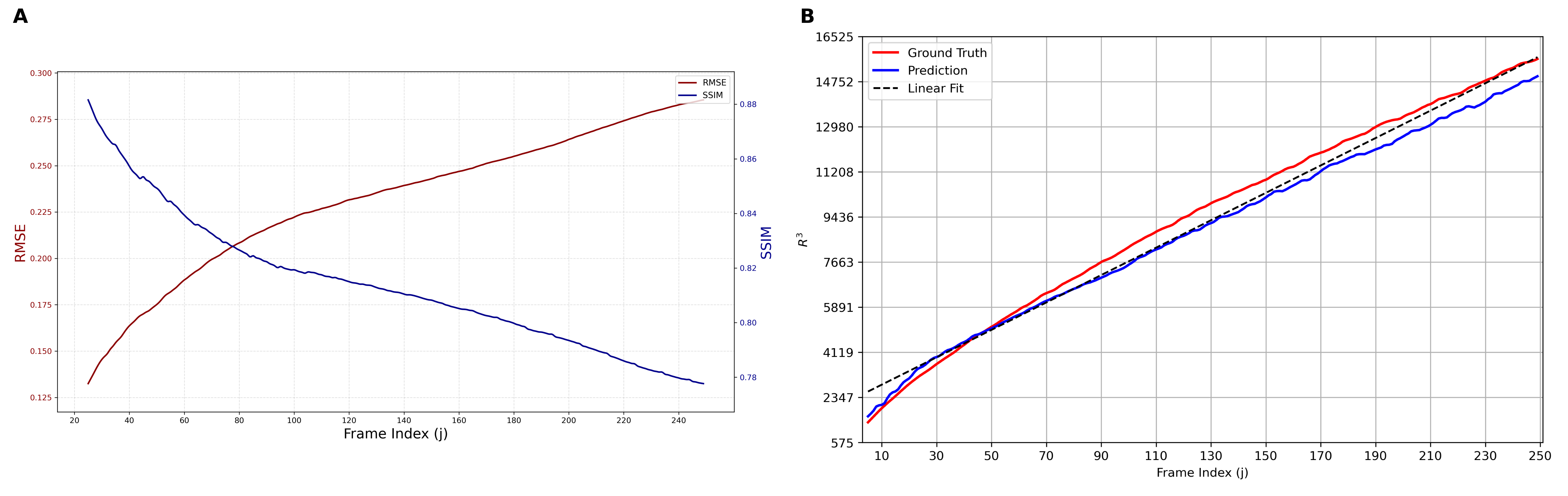}
\caption{Accuracy metrics for phase coarsening prediction using the 10$\rightarrow$50 model, evaluated on the 5$\rightarrow$245 test task: (A) RMSE (red) and SSIM (blue) of the predictions as a function of frame index $j$; (B) temporal evolution of the average cubed particle radius, $\langle R^3\rangle$, extracted from the predicted and ground-truth microstructural sequences at each frame, together with the corresponding linear fit.}
\label{fig7}
\end{figure}

Figure~\ref{fig7} summarizes the averaged metrics across the 50 test samples. Figure~\ref{fig7}.A shows the mean RMSE and SSIM over the dataset, starting from $t=50$ and computed at every frame. These results indicate that the network captures the principal morphological characteristics despite the reduced temporal context. Figure~\ref{fig7}.B compares the temporal evolution of the average cubed particle radius, $\langle R^3\rangle$, for the predicted and ground-truth sequences, together with a linear fit. The predicted $\langle R^3\rangle$ closely follows that of the ground truth, indicating agreement beyond pixel-level visual similarity even with fewer input frames.

\subsubsection{Predicting 50 Frames from 10 Input Frames Using the 10$\rightarrow$10 Model}

\begin{figure}
\centering
\includegraphics[width=0.95\linewidth]{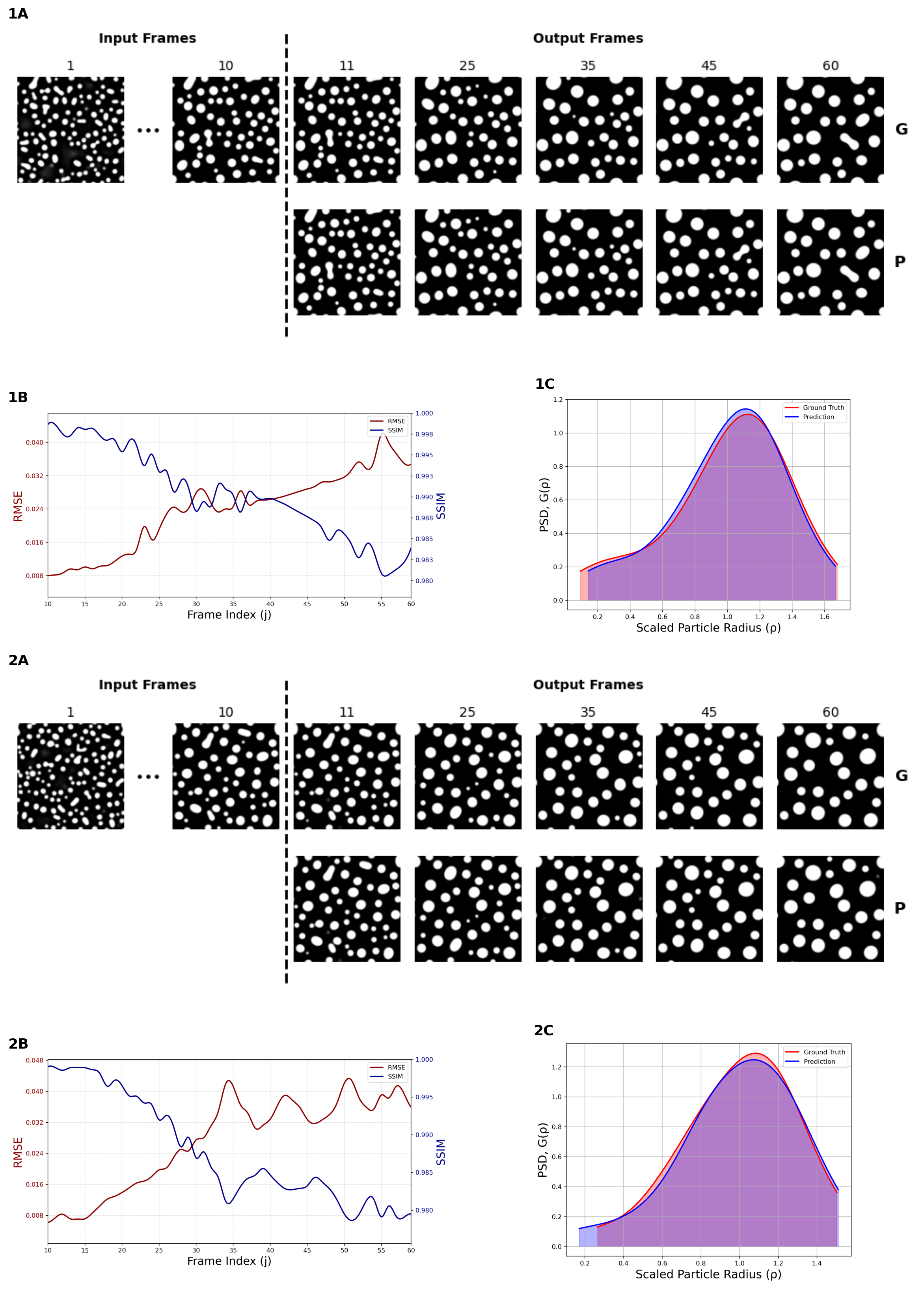}
\caption{Phase coarsening prediction using the 10$\rightarrow$10 model, evaluated on the 10$\rightarrow$50 test task. Two representative test samples are displayed (numerically indexed). (A) Predicted versus ground-truth microstructures at $t = 11, 25, 35, 45,$ and $60$; (B) RMSE and SSIM computed at each frame across the prediction horizon; (C) PSDs of the prediction and ground truth at $t = 60$.}
\label{fig8}
\end{figure}

For the 10$\rightarrow$50 task, we assess performance on 50 test samples with the 10$\rightarrow$10 model, using iterative roll-out to extend its predictions to 50 frames; two representative cases are shown in Fig.~\ref{fig8}. As in the earlier cases, only the input frames at $t=1$ and $t=10$ are shown, while the predicted and ground-truth outputs appear at $t=11, 25, 35, 45,$ and $60$ (Figs.~\ref{fig8}.1.A and \ref{fig8}.2.A). The predicted sequences reflect the ongoing coarsening process across these frames, with smaller particles steadily fading out while larger particles continue to grow at their expense, in line with the trend seen in the ground truth. The predicted frames track the ground truth well across the forecast horizon, with only minor pixel-level differences visible at both early and later time steps. Figs.~\ref{fig8}.1.B and \ref{fig8}.2.B show the corresponding frame-wise RMSE and SSIM. RMSE stays below 0.065 and SSIM remains above 0.96 for both samples, although the curves fluctuate slightly more across the horizon than those of the model trained directly on the 10$\rightarrow$50 task (Fig.~\ref{fig2}). Figs.~\ref{fig8}.1.C and \ref{fig8}.2.C compare the PSDs of the predicted and ground-truth microstructures at $t=60$, where the predicted PSDs closely follow the ground-truth distributions.

\begin{figure}
\centering
\includegraphics[width=0.95\linewidth]{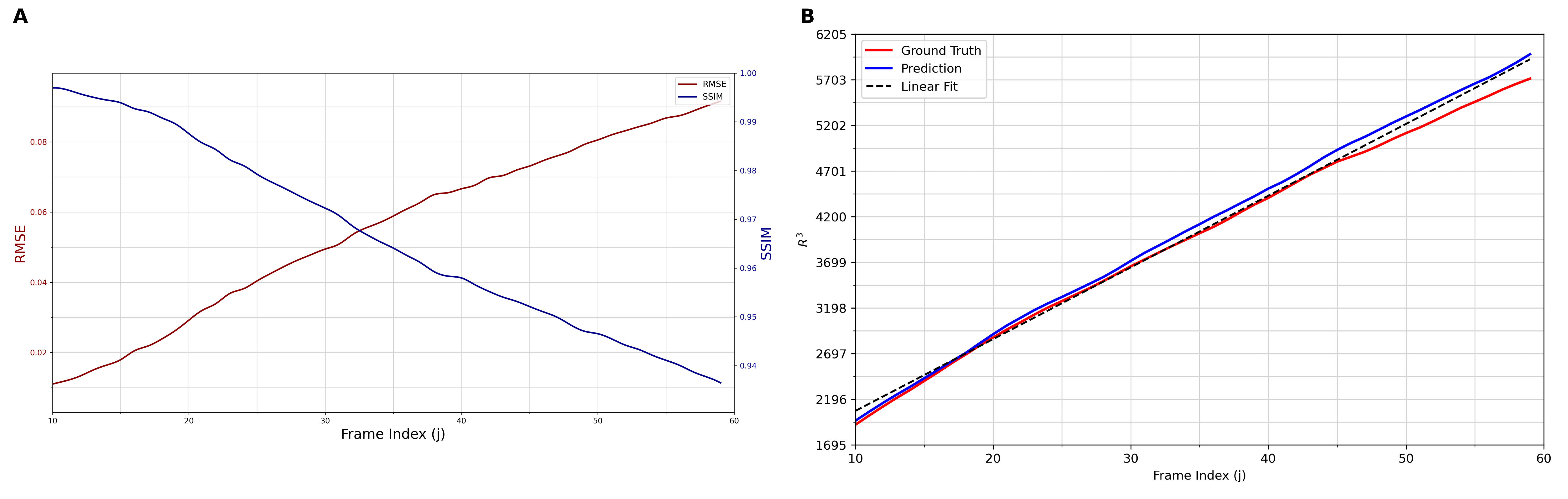}
\caption{Accuracy metrics for phase coarsening prediction using the 10$\rightarrow$10 model, evaluated on the 10$\rightarrow$50 test task: (A) RMSE (red) and SSIM (blue) of the predictions as a function of frame index $j$; (B) temporal evolution of the average cubed particle radius, $\langle R^3\rangle$, extracted from the predicted and ground-truth microstructural sequences at each frame, together with the corresponding linear fit.}
\label{fig9}
\end{figure}

Figure~\ref{fig9} presents the aggregated results across the 50 test samples for this model. Figure~\ref{fig9}.A shows the mean RMSE and SSIM over the dataset at each predicted frame. Figure~\ref{fig9}.B compares the temporal evolution of the average cubed particle radius, $\langle R^3\rangle$, between the predicted and ground-truth sequences, together with a linear fit. The agreement between these statistics indicates that the model captures the coarsening behavior of the ground truth reasonably well, even when tested beyond its trained output horizon.

\subsubsection{Comparison of Models Trained on 10$\rightarrow$50 and 10$\rightarrow$10 Sequences}

\begin{figure}
\centering
\includegraphics[width=0.95\linewidth]{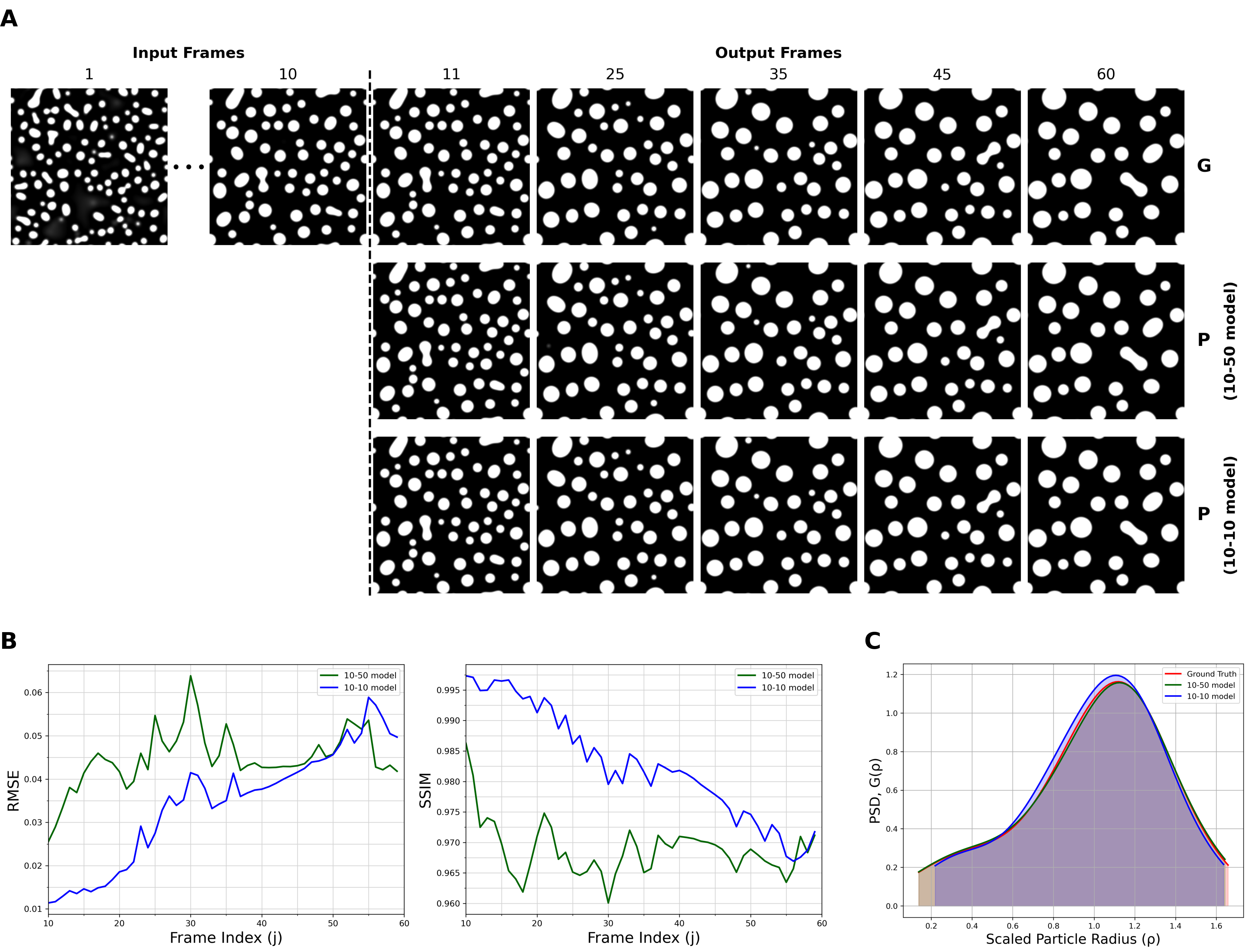}
\caption{Comparison of the 10$\rightarrow$50 and 10$\rightarrow$10 model variants on a representative test sample.
    (A) Microstructure evolution: the two input frames (1 and 10) are followed by predicted frames 11, 25, 35, 45, and 60.
    The top row shows the ground truth, and the middle and bottom rows show the predictions of the 10$\rightarrow$50 and 10$\rightarrow$10 models, respectively. 
    (B) Frame-wise RMSE (left; lower is better) and SSIM (right; higher is better) between the predictions and the ground truth for both model variants.
    (C) PSDs from the final predicted frame (frame 60) for the ground truth, the 10$\rightarrow$50 model, and the 10$\rightarrow$10 model, where $\rho$ is the particle radius normalized by the mean radius.
    }
\label{fig10}
\end{figure}

As mentioned earlier, the 10$\rightarrow$10 model is extended to a 50-frame horizon using the iterative roll-out strategy, while the 10$\rightarrow$50 model forecasts the same 50 frames directly. To examine how the training output length affects long-horizon prediction, Figure~\ref{fig10} compares the two variants on a representative sample, with identical input frames and ground truth.

Figure~\ref{fig10}.A compares the predicted microstructures of both variants with the ground truth at selected frames. Both variants closely reproduce the ground-truth microstructures throughout the prediction horizon, including the size, shape, and spatial arrangement of the particles, and the two predictions are closely comparable. Only minor differences appear toward the final frames. Because these differences are difficult to discern visually, they are quantified using frame-wise error metrics and PSDs in Figures~\ref{fig10}.B and \ref{fig10}.C.

Figure~\ref{fig10}.B shows the frame-wise RMSE and SSIM of both variants with respect to the ground truth. For this sample, the 10$\rightarrow$10 model achieves lower RMSE and higher SSIM over most of the prediction horizon, up to approximately frame 50. Beyond this point, the error of the 10$\rightarrow$10 model increases as errors accumulate across roll-out steps, so that its RMSE becomes slightly higher than that of the 10$\rightarrow$50 model, and the SSIM values of the two variants converge to approximately 0.97 at the final frame.

The PSD from the final predicted frame (Figure~\ref{fig10}.C) shows that both variants closely reproduce the particle-size statistics of the ground truth, matching the location of its peak and the overall shape of the distribution.

\begin{figure}
\centering
\includegraphics[width=0.95\linewidth]{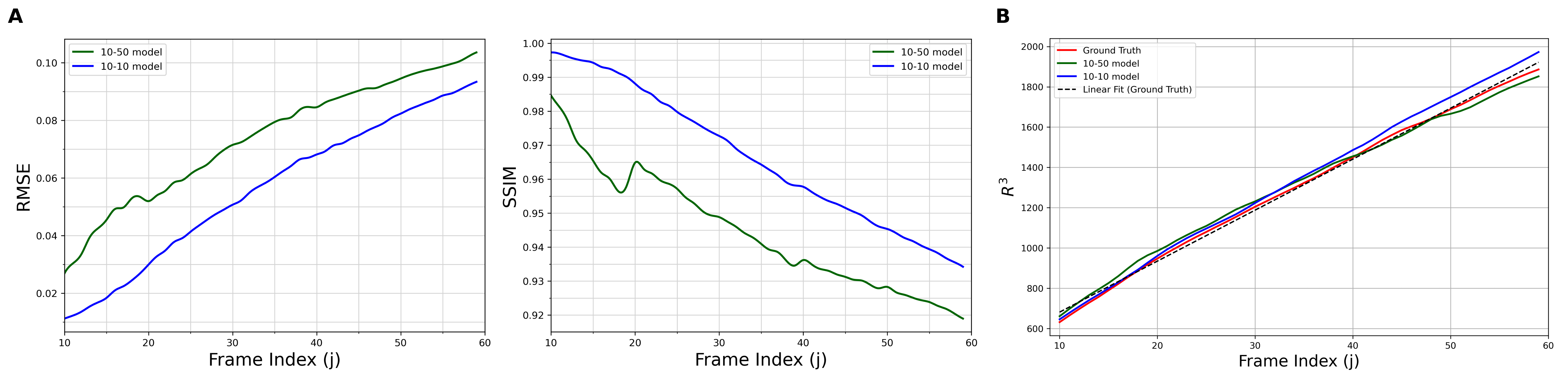}
\caption{Comparison of the 10$\rightarrow$50 and 10$\rightarrow$10 model variants averaged over all 50 test samples.
    (A) Frame-wise mean RMSE (left; lower is better) and SSIM (right; higher is better) between the predictions and the ground truth for both model variants over the predicted frames 11--60.
    (B) Average cubed particle radius $\langle R^3 \rangle$ as a function of frame index for the ground truth, the 10$\rightarrow$50 model, and the 10$\rightarrow$10 model, where $R$ is the equivalent particle radius. The dashed line is a linear fit to the ground truth, consistent with the $\langle R^3 \rangle \propto t$ scaling expected for diffusion-controlled coarsening.
    }
\label{fig11}
\end{figure}

Averaged over all 50 test samples (Fig.~\ref{fig11}), the 10$\rightarrow$10 model likewise achieves lower RMSE and higher SSIM throughout the prediction horizon. Both models closely reproduce the evolution of the average cubed particle radius, $\langle R^3 \rangle$, indicating that they capture the coarsening kinetics of the ground truth.

Overall, both variants provide accurate long-horizon predictions. The 10$\rightarrow$10 model is more accurate on average, although its error accumulates as it feeds on its own predictions across roll-out steps, whereas the 10$\rightarrow$50 model produces the full 50-frame prediction directly without iterative roll-out.

\subsection{Dendritic Growth}
The growth of dendritic crystals during solidification forms a pattern that resembles a snowflake-like crystal. Dendritic crystal growth originally results from a morphological instability of the growth front. This instability is driven by negative temperature gradients ahead of the solid-liquid interface together with anisotropy in the interfacial energy. Such instability phenomena are difficult to predict by simulations and DL. In addition, dendritic growth is a multi-physical process that involves concurrent phase transformation, long-range heat and mass transport, and interface instability. Hence, predicting the microstructure images from crystal growth is more challenging than that for phase coarsening processes. We will employ all the datasets from Yang et al.'s work \cite{yang2021self} for training and prediction of dendritic growth.

\subsubsection{Predicting Pattern Formation in Dendritic Growth (10$\rightarrow$50) }
\begin{figure}[h!]
\centering
\includegraphics[width=0.95\linewidth]{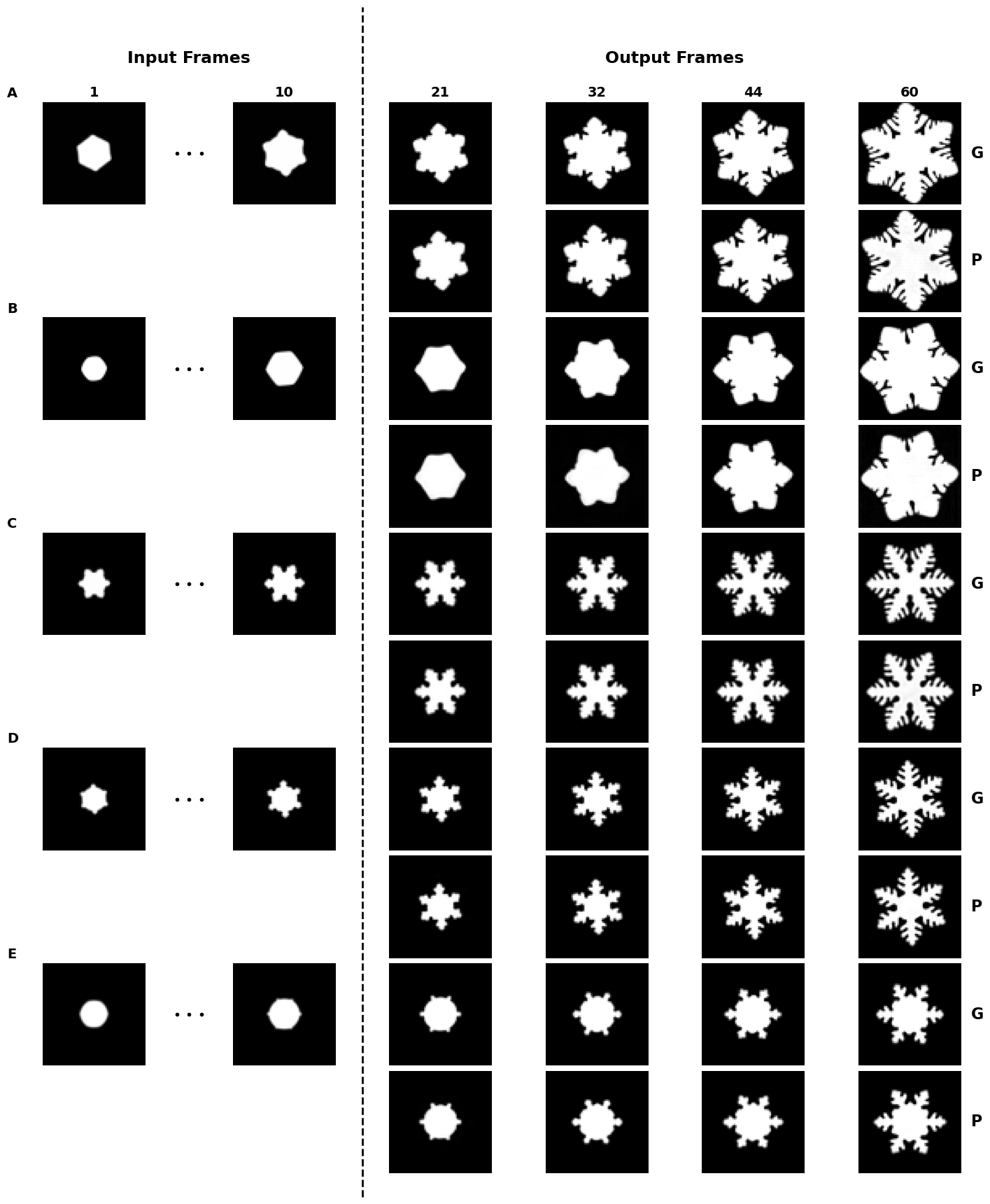}
\caption{Representative predictions of dendritic crystal growth for five test cases (rows A-E). Input frames at $t=1$ and $t=10$ are shown alongside predicted (P) and ground-truth (G) frames at $t=21, 32, 44,$ and $60$.}
\label{fig12}
\end{figure}

\begin{figure}
    \centering
    \includegraphics[width=0.95\linewidth]{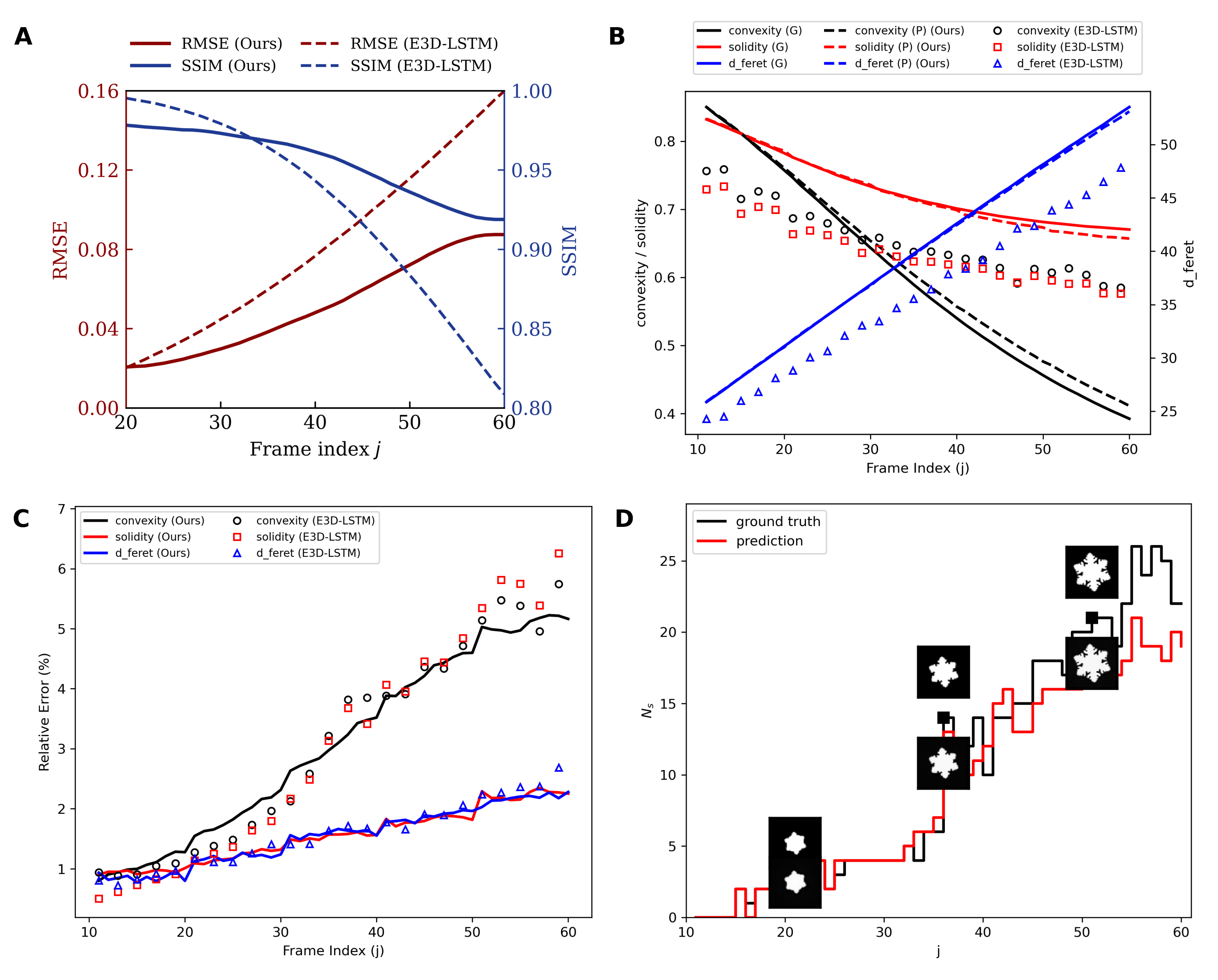}
    \caption{Evaluation of the prediction performance of the proposed model for dendritic crystal growth. (A) RMSE (dark red) and SSIM (dark blue) of the predictions, averaged over 900 testing samples, for frames $j = 21$--$60$. (B) Variation of Feret diameter $d_{\text{feret}}$, convexity, and solidity during crystal growth, averaged over 900 testing samples. Ground-truth results (G) are shown with solid lines, whereas predicted results (P) are represented by dashed lines. The geometric features were extracted from binarized images using scikit-image in Python. (C) Frame-wise relative prediction errors of $d_{\text{feret}}$, convexity, and solidity, averaged over 900 testing samples as a function of frame index $j$. In (A)--(C), the hollow markers show the results reported by Yang et al.~\cite{yang2021self}. (D) Evolution of secondary branching in a dendritic crystal for a representative testing case. $N_s$ denotes the number of secondary branches on a primary dendritic arm. Insets above and below the curves illustrate the crystal morphologies from the ground truth and predictions, respectively, at the time instances indicated by the black squares.}

    \label{fig:13}
\end{figure}

In testing, our trained model was employed to predict 50 future frames from 10 consecutive input frames, taken from the first half of each simulation, which is consistent with the input--output configuration used during training. Figure~\ref{fig12} shows representative predictions for five test cases (rows A-E), where the input frames at $t=1$ and $t=10$ are shown alongside predicted (P) and ground-truth (G) frames at $t=21, 32, 44,$ and $60$. For all cases, the predicted dendritic morphology closely matches the ground truth, which confirms that our proposed model successfully captures both the overall crystal envelope and finer features such as the positions of secondary side branches. Figure~\ref{fig:13}.A depicts the RMSE and SSIM of the predictions, averaged over 900 testing samples. Although the prediction error increases faster with forecast time, which may be attributed to the more complex dynamics and morphology of the dendritic growth, our model generally performs well in pixel-wise comparisons. 

To assess the proposed model performance, we characterize the predicted dendritic morphology using three shape descriptors: the Feret diameter ($d_{\text{feret}}$), convexity, and solidity. Each predicted and ground-truth frame is binarized at a threshold of 0.5, and the largest connected region is taken as the dendrite; the descriptors are then computed in Python using scikit-image \cite{vanderWalt14}, following the definitions of Yang et al.~\cite{yang2021self}. The Feret diameter is defined as the maximum distance between two parallel tangent lines touching the shape and provides a measure of the overall linear extent of the dendrite. Convexity is computed as the ratio $L_h/L_c$, where $L_h$ is the convex hull perimeter and $L_c$ is the crystal perimeter, while solidity is computed as $A_c/A_h$, where $A_c$ is the crystal area and $A_h$ is the convex hull area; together these quantify the degree of concavity and compactness of the growing crystal. Figure~\ref{fig:13}.B shows the time evolution of these descriptors averaged over all 900 testing samples, with ground-truth (G, solid lines) and predicted (P, dashed lines) curves in close agreement throughout the growth process. Figure~\ref{fig:13}.C reports the frame-wise relative prediction error of $d_{\text{feret}}$, convexity, and solidity, averaged over all 900 testing samples, confirming that the model reproduces the dendritic shape evolution with consistently low error throughout the forecast horizon. For comparison, the corresponding results of Yang et al.~\cite{yang2021self} for RMSE, SSIM, Feret diameter, convexity, and solidity are shown in Figs.~\ref{fig:13}.A--C. Fig.~\ref{fig:13}.A shows that our RMSE values are smaller than those of Yang et al.~\cite{yang2021self}, and our SSIM values are higher than theirs in the range between 30 and 60 frames. Therefore, our model performs better than that of Yang et al.~\cite{yang2021self} in pixel-wise comparisons. In Fig.~\ref{fig:13}.C, the frame-wise relative prediction errors in solidity from Yang et al.~\cite{yang2021self} are much higher than ours. This indicates that our model predicts the morphology more accurately than the model of Yang et al.~\cite{yang2021self}. Since the results of Yang et al.~\cite{yang2021self} are taken from the original study rather than reproduced in this work, differences in implementation and evaluation settings may also contribute to the observed gaps.

Beyond global shape descriptors, we further examine the model's ability to reproduce local dendritic structural features by tracking the number of secondary branches, $N_s$, formed on a primary dendritic arm as a function of time. Figure~\ref{fig:13}.D compares the predicted and ground-truth branch counts for a representative test case, with crystal morphology insets illustrating the ground-truth (above) and predicted (below) structures at the corresponding time instances. The close agreement between the predicted and ground-truth branching curves indicates that the model accurately captures the frequency and timing of side-branching events near the dendritic tip.

\subsubsection{Skeleton-Based Topological Analysis of Dendritic Morphology}

To quantify the structural evolution of the dendrite beyond simple shape or area metrics, and to assess whether the model preserves not only the pixel-level appearance but also the underlying topological structure of the crystal, we performed a morphological skeleton analysis on both the ground-truth and predicted growth sequences for a representative test sample. Binary masks were extracted at each timestep by thresholding at 0.5, and reduced to a one-pixel-wide medial-axis skeleton using the Zhang--Suen thinning algorithm \cite{Zhang-Suen10} implemented in \texttt{skimage.morphology.skeletonize}. This transformation preserves the topology and connectivity of the growth pattern, its branches, junctions, and tips, while removing the bulk area information that would otherwise dominate a simpler shape analysis.

\begin{figure}
    \centering
    \includegraphics[width=0.7\linewidth]{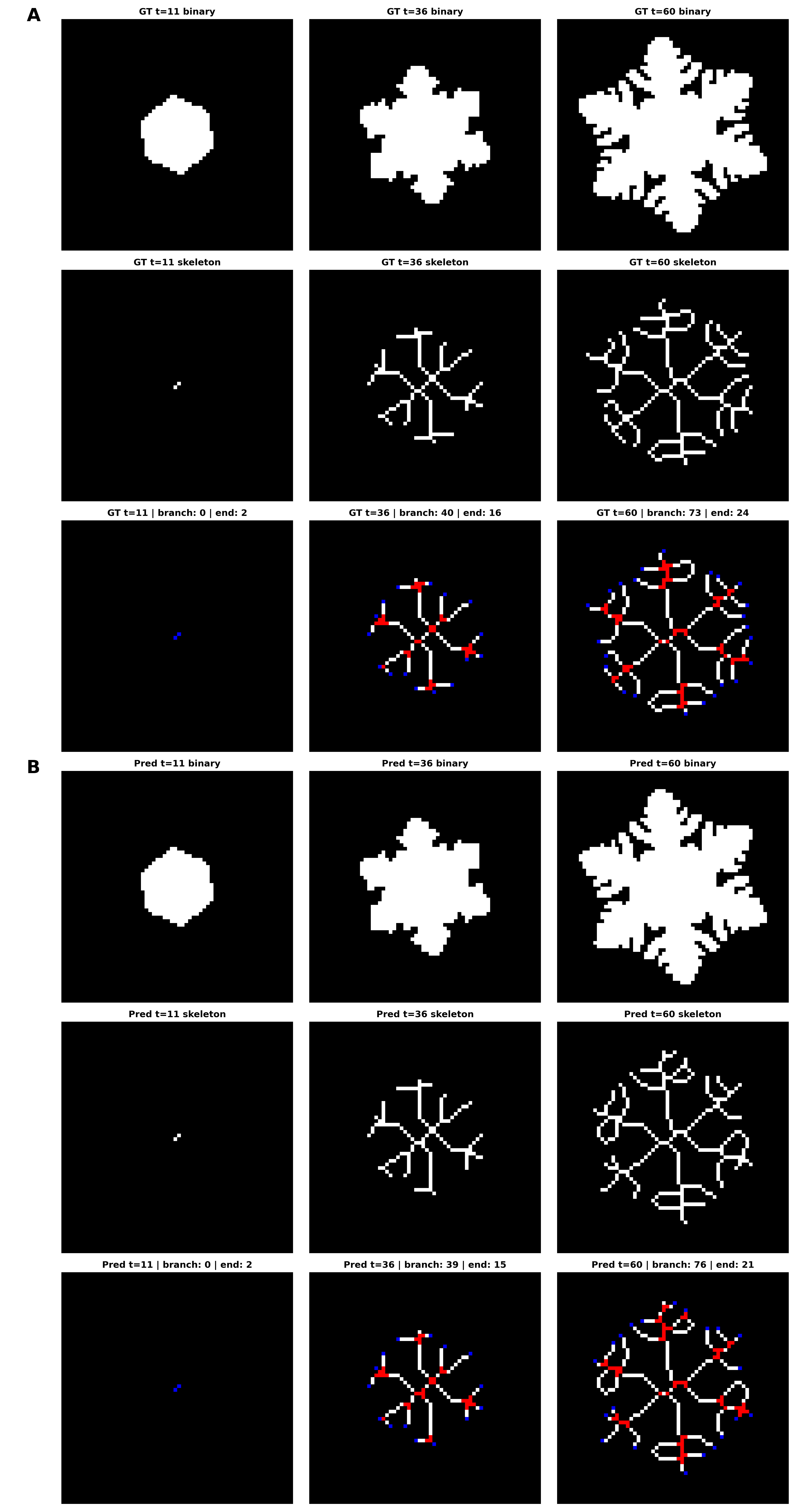}
    \caption{Skeleton-based topological analysis of dendritic morphology. (A) Ground-truth binary mask, extracted skeleton, and classified topology (branch points in red, endpoints in blue) at $t=11$, $36$, and $60$. (B) Corresponding predicted binary mask, skeleton, and topology at the same time steps.}
    \label{fig:14}
\end{figure}

From each skeleton, we classified pixels by local connectivity using a $3\times3$ neighbor-counting convolution: endpoints (degree-1 nodes, corresponding to actively growing dendritic tips) and branch points (degree $\geq 3$ nodes, corresponding to locations where a side-branch nucleates off a primary arm). Figure~\ref{fig:14} shows this analysis at three representative time steps ($t=11$, $36$, and $60$) for both the ground truth (Fig.~\ref{fig:14}.A) and the corresponding prediction (Fig.~\ref{fig:14}.B): the binary mask, the extracted skeleton, and the classified topology overlaid on the skeleton, with branch points in red and endpoints in blue.

At $t=11$, both the ground-truth and predicted skeletons reduce to a short line segment, with 0 branch points and 2 endpoints in each case (Figs.~\ref{fig:14}.A and \ref{fig:14}.B). This reflects the near-isotropic, pre-branching stage of growth, where the crystal has not yet broken symmetry into distinct arms. At $t=36$, the crystal has transitioned into a clearly dendritic morphology, with six primary arms extending outward along preferred crystallographic directions, consistent with the six-fold anisotropy expected in dendritic solidification. The ground-truth skeleton (Fig.~\ref{fig:14}.A) contains 40 branch points and 16 endpoints, while the predicted skeleton (Fig.~\ref{fig:14}.B) yields 39 branch points and 15 endpoints, closely matching the emergence of secondary side-branches along each primary arm. At $t=60$, the structure has developed further: the ground truth (Fig.~\ref{fig:14}.A) reaches 73 branch points and 24 endpoints, while the prediction (Fig.~\ref{fig:14}.B) reaches 76 branch points and 21 endpoints. In the ground truth, the growth in branch-point count outpaces the growth in endpoint count between $t=36$ and $t=60$ ($+33$ vs.\ $+8$), indicating that later-stage growth is dominated by the sub-branching of existing arms rather than the nucleation of entirely new terminal tips, i.e., the six-fold primary structure is preserved while complexity accumulates through secondary and tertiary branching; the prediction (Fig.~\ref{fig:14}.B) reproduces this same trend, with only small deviations in the exact branch-point and endpoint counts.

This comparison is important because pixel-wise metrics,
such as RMSE and SSIM, and global shape descriptors,
such as Feret diameter and solidity, primarily
characterize image-level agreement and overall dendritic
morphology. These measures may not fully capture the
connectivity and spatial arrangement of dendritic branches.
The skeleton-based analysis provides a complementary
assessment of local structural features, including
branch points and terminal endpoints. As shown in Fig.~\ref{fig:14}, the predicted dendritic structures reproduce the characteristic six-fold symmetry and exhibit branching patterns and skeleton-based connectivity features that closely agree with the ground truth. Although small differences in branch-point
and endpoint counts emerge as the crystal grows,
the overall structural evolution remains consistent
with the ground truth. These results provide additional
evidence that the proposed model captures important
characteristics of dendritic branching beyond the
overall crystal shape. Nevertheless, the analysis
is based on a representative test case, and agreement
in skeleton-based descriptors does not necessarily
imply recovery of the underlying physical branching
mechanisms.

\subsection{Computational Performance and Inference Efficiency}
Table~\ref{Table:1} summarizes the inference time, floating point operations (FLOPs) of the trained model, and phase-field simulation time for the two cases, phase coarsening and dendritic growth. For phase coarsening, our model requires approximately 0.24 s of wall-clock inference time per test case of 50 predicted frames, and 0.149T FLOPs, reflecting the higher computational cost for higher resolution or larger simulation size ($256 \times 256$). Our model was trained for 93.7 hours for microstructure evolution predictions during the phase coarsening process. However, the training time is a one-time cost, enabling repeated application at negligible computational expense without re-training.
A single phase-field simulation for phase coarsening takes about 10 hours based on GPU high-performance computers. Ten phase-field simulations will cost more than 100 hours, which is longer than our model's training time. Therefore, our model offers a significantly lower computational cost and is highly valuable for repeated forecasting long-sequence predictions.

For dendritic growth, the inference in our  model requires approximately 1 minute 10 seconds for all 900 test cases, which results in 0.077 s per test case at $64 \times 64$ resolution. This is approximately 7.3 times faster than the inference time of 0.56 s per case reported for the E3D-LSTM model \cite{yang2021self}. However, the E3D-LSTM inference time is taken from the original study rather than measured in this work, so the two values may have been obtained under different hardware, software, and implementation settings; this comparison should therefore be regarded as indicative rather than a direct benchmark. In addition, the substantially lower FLOP count (9.327G) for dendritic growth using the proposed model is consistent with its smaller spatial resolution. These results indicate that the fully convolutional design remains computationally efficient for microstructure evolution predictions at different spatial scales, demonstrating potential use as an efficient tool for high-resolution and long-horizon evaluation.

\begin{table}[h!]
\caption{Inference times, FLOPs, and phase-field simulation times for microstructure evolution predictions during the processes of phase coarsening and dendritic growth from our model and E3D-LSTM \cite{yang2021self}}
\centering
\small
\renewcommand{\arraystretch}{1.3}
\begin{tabular}{|>{\centering\arraybackslash}p{2.6cm}|>{\centering\arraybackslash}p{2.2cm}|>{\centering\arraybackslash}p{1.9cm}|>{\centering\arraybackslash}p{1.9cm}|>{\centering\arraybackslash}p{2.0cm}|}
\hline
 & \textbf{Model} & \textbf{Inference Time per Case (s) (GPU)} & \textbf{FLOPs During Inference} & \textbf{Phase-Field Simulation (GPU)} \\
\hline
Phase Coarsening (50 frames, $256 \times 256$) & Ours & 0.24 & 0.149T & $\sim$10 h \\
\hhline{|=|=|=|=|=|}
Dendritic Growth (50 frames, $64 \times 64$) & Ours & 0.077 & 9.327G & N/A\\
\hline
Dendritic Growth (50 frames, $64 \times 64$) & E3D-LSTM & 0.56 & N/A & N/A \\
\hline
\end{tabular}
\label{Table:1}
\end{table}

\section{Conclusions}
\label{sec:conclusion}

In this work, we investigated fully convolutional spatiotemporal learning for predicting microstructure evolution in two coupled phase-field systems: diffusion-driven phase coarsening and dendritic solidification. Using only single-channel microstructure observations, the proposed framework learns spatiotemporal dynamics without requiring the complete set of coupled physical fields as input. The framework enables direct multi-frame forecasting and extended prediction through iterative rollout, providing an efficient alternative to repeated phase-field simulations. 
For phase coarsening, the proposed model reproduced characteristic microstructural changes, including particle growth and disappearance, with predicted particle-size distributions and coarsening statistics showing good agreement with reference simulations. Long-horizon experiments further demonstrated that important statistical evolution trends could be captured even as spatial prediction errors accumulated over time. These findings highlight the importance of evaluating both morphological accuracy and statistical characteristics when assessing long-term microstructure predictions. 
For dendritic solidification, the proposed model captured anisotropic crystal growth and secondary branching structures. Quantitative evaluations using geometric descriptors and skeleton-based analysis demonstrated its ability to reproduce important morphological and structural characteristics of dendritic evolution. Together, the results from these two distinct physical processes demonstrate the potential of fully convolutional spatiotemporal learning for efficient prediction of complex microstructure evolution from partial physical-state observations. Despite these promising results, prediction errors accumulate over extended forecasting horizons, and the models have primarily been evaluated under physical conditions represented in the training data. Future work will investigate generalization across material parameters and processing conditions, improved physical consistency, and uncertainty-aware prediction under partial-state observations. These developments will support the advancement of reliable and computationally efficient surrogate models for microstructure evolution.

\section*{Declaration of competing interest} 
The authors declare that they have no known competing financial interests or personal relationships that could have appeared to influence the work reported in this paper.

\section*{Code and Data Availability}
The code developed for this work and the datasets generated and analyzed during the current study can be found here: \url{https://github.com/nmadhavaredd/Phase-Coarsening}.

\section*{Declaration of generative AI and AI-assisted technologies in the manuscript preparation process} 
During the preparation of this work the author(s) used ChatGPT in order to improve language and readability. After using this tool/service, the author(s) reviewed and edited the content as needed and take(s) full responsibility for the content of the publication.

\section*{Acknowledgment}
X. Li's work was partially funded by the Division of Mathematical Sciences, National Science Foundation with the award numbers 2410678. 

\bibliographystyle{elsarticle-num} 

\bibliography{reference}

\end{document}